\documentclass{article}

\usepackage{microtype}
\usepackage{graphicx}
\usepackage{subcaption}
\usepackage{booktabs} 

\usepackage[hypertexnames=false]{hyperref}

 \usepackage[preprint]{icml2027}

\usepackage[T1]{fontenc}
\usepackage[utf8]{inputenc}
\usepackage{amsmath,amssymb,amsthm}
\usepackage{mathtools}
\usepackage{bm}
\usepackage{multirow}
\usepackage{enumitem}
 
\usepackage{algorithm}
\usepackage[noend]{algpseudocode}
\usepackage{tikz}
\usepackage{float}
\usepackage{xcolor}
\usepackage{cleveref}
\usepackage{url}
\usepackage{doi}
\usepackage[htt]{hyphenat}
\usepackage{listings}
\usepackage{caption}

\newtheorem{theorem}{Theorem}
\newtheorem{lemma}{Lemma}

\newtheorem{proposition}{Proposition}
\newtheorem{definition}{Definition}
\newtheorem{example}{Example}
\newtheorem{assumption}{Assumption}
\theoremstyle{remark}
\newtheorem{remark}{Remark}

\DeclareMathOperator*{\argmax}{arg\,max}

\newcommand{\R}{\mathbb{R}}

\icmltitlerunning{Context-Aware LLM Agents as World-to-Game Bridges}

\begin{document}

\twocolumn[
  \icmltitle{Context-Aware LLM Agents as World-to-Game Bridges for Solving Open Games}



  \begin{icmlauthorlist}
    \icmlauthor{Youzhi Zhang}{anon}
  \end{icmlauthorlist}

  \icmlaffiliation{anon}{Hong Kong Institute of Science \& Innovation, Chinese Academy of Sciences}

  \icmlcorrespondingauthor{Youzhi Zhang}{}

  \icmlkeywords{Game theory, LLM agents, Context-aware planning, Open games, Urban network security games}

  \vskip 0.3in
]



\printAffiliationsAndNotice{}  

\begin{abstract}
Game theory underpins many high-stakes applications---security, defense, resource allocation, auctions, and negotiation---yet practical deployment is blocked by a fundamental tension: models faithful enough to capture reality are typically intractable, while models simple enough to solve discard the information that actually matters. In real deployments the game is also dynamic and open: its parameters change over time, and the decisive information arrives as unstructured, semantic, and drifting context (traffic reports, road closures, observed trajectories, market signals). Existing solvers---equilibrium algorithms,   deep RL, or pure LLM-generated policies---cannot consume such context, because they assume a fully specified, fixed, numeric game.
We introduce the Context-Aware Game-Theoretic Agent (CAGTA), a general framework that resolves this tension. An LLM acts  as a \emph{world-to-game bridge}: it interprets the unstructured context stream and maps it into the numeric parameters of a game that a solver can handle, thereby deciding \emph{what to be robust against}, while the solver decides \emph{how to be optimal}. Experiments on urban network security games and   repeated auctions with a changing market context demonstrate substantial gains over   baselines.

\end{abstract}

\section{Introduction}\label{sec:intro}
Game theory \citep{shoham2008multiagent} models strategic interaction in a wide range of real-world applications---security, defense, adversarial resource allocation, auctions, negotiation, and beyond---in which agents with competing objectives must be reasoned about. Researchers have made substantial progress in solving games, including computing equilibria via linear programs \citep{von1953theory,von1996efficient,shoham2008multiagent}; developing scalable algorithms such as double oracle \citep{mcmahan2003planning,zhang2024dag}, counterfactual regret minimization \citep{zinkevich2008regret,meng2026faster}, and, more recently, stochastic optimization methods \citep{gempapproximating2024,meng2025reducing,zhuang2026tree}. Breakthroughs---most notably superhuman performance in Go \citep{silver2016mastering,silver2017mastering} and heads-up no-limit Texas hold'em \citep{moravvcik2017deepstack,brown2018superhuman,brown2019superhuman}---are key milestones in AI. 
However, applying game theory in practice faces a fundamental dilemma: a model faithful enough to capture the real situation is typically too complex to solve, whereas a model simple enough to solve discards information that actually matters. The usual resolution is to commit to one side---oversimplify until the game is solvable, or keep the model rich and accept intractability.

That trade-off is sharper when the game is not a fixed object. In deployment the true parameters are unknown and drift, so a one-shot simplification is soon the wrong game, while a model that stays fully faithful remains intractable. We therefore study \emph{open games with varying context}: strategic settings in which the true game is not only unknown but changes over time, and the information that matters arrives as \emph{context}---unstructured, semantic reports and observations that a numeric solver cannot consume.
Existing solvers (equilibrium computation, deep RL, pure LLM-generated policies) assume a fully specified, fixed, numeric game. That assumption fails in two ways. First, the game is \emph{dynamic}: parameters drift after planning, so a once-optimal strategy becomes exploitable. Second, the decisive information arrives as context that a context-blind solver cannot consume, so a strategy that ignores it can be badly wrong for the situation at hand. A concrete instance is urban network security games (UNSGs) \citep{Jain11,Jain2013,zhang2017optimal,zhang2019optimal,zhuang2026graphchase}, which model the deployment of patrol officers on a city road network to intercept a criminal escaping from an incident. The information that matters---traffic bulletins, road closures, observed trajectories, operational signals---arrives as unstructured, semantic, and drifting context. Planning is NP-hard, and existing solvers \citep{li2021cfr,xue2021solving,xue2022nsgzero,li2023solving,li2024grasper} cannot consume this stream.

Closing the gap requires a component that can dynamically interpret varying context into the numeric parameters of a solvable game.
Large language models (LLMs) \citep{ke2025survey} can \emph{read} heterogeneous context and reason about what it implies.
We use that capability as a \emph{world-to-game bridge}: the LLM interprets the context stream into the numeric parameters of a game that a solver can handle, thereby deciding \emph{what to be robust against}, while exact, fast components decide \emph{how to be optimal}. We organize this division of labor into the \textbf{Context-Aware Game-Theoretic Agent} (CAGTA), a re-planning loop---plan, run, observe context, detect drift, re-plan---in which the LLM interpreter   stays off the decision path and is invoked only when the context leaves the planned-for uncertainty set.

\textbf{Contributions.}
\begin{enumerate}[leftmargin=*, itemsep=2pt]
    \item \emph{A general framework for open games with varying context.} CAGTA is an LLM agent that acts as a world-to-game bridge. We prove that a correct context refinement can  improve the robust value of the plan (Propositions~\ref{prop:refine} and \ref{pro:small-refinement}).
    \item \emph{Theoretical guarantees.} Re-plans compose into an approximate maximin strategy of the meta-game under evolving context, with an explicit, additive error budget (Theorem~\ref{thm:meta}).
    \item \emph{Experimental evaluation.} We instantiate CAGTA on urban network security games and   repeated auctions with a changing market context.
    Results  demonstrate substantial gains over context-blind  baselines, and separate the contribution of the bridge from that of the exact solver.
\end{enumerate}

\section{Related Work}\label{sec:related}

\noindent\textbf{Solving imperfect-information extensive-form games.}
A large literature develops techniques for solving extensive-form games, including subgame solving \citep{burch2014solving,brown2017safe,moravvcik2017deepstack,brown2018superhuman} together with counterfactual regret minimization \citep{meng2026efficient}, methods for repeated games with uncertain payoffs \citep{zhang2022no}, and methods for multiplayer games \citep{zhang2022correlation}. These techniques assume that the game is given and fixed, and therefore do not apply to open games whose parameters must be inferred from varying context.

\medskip\noindent
\textbf{LLM agents for games.} LLMs are increasingly used to generate policies and reason about games. Code-Space Response Oracles (CSRO) \citep{hennes2026code} generate executable Python policies and refine them via best-response loops. Game of Thoughts \citep{kempinski2025game} uses LLMs as best-response oracles in a double-oracle/PSRO style loop, and \emph{States as Strings as Strategies} \citep{gemp2024steering} makes language itself the game object---modeling dialogue as an extensive-form game over LLM string transitions and steering the LLM with game-theoretic equilibrium solvers, with the games synthesized from natural language. Hypothetical Minds \citep{cross2024hypothetical} maintains and scores natural-language hypotheses about the game and the other agents from observations and plans with the best-scoring one. 
RHM \citep{liu2026solving} deploys LLM agents to solve repeated games by modeling changing behaviors and adapting strategically. 
PrimeNash \citep{liu2026llm} has LLM agents derive closed-form Nash equilibria with machine-checkable proofs, and LegoNE \citep{li2026discovering} discovers approximate-equilibrium algorithms whose worst-case guarantees are automatically certified. These methods use LLMs as \emph{proposers} but not as \emph{context fusers}: they solve a game whose parameters are given, rather than interpreting the world to obtain those parameters.

\medskip\noindent
\textbf{From language to games: autoformalization and code world models.} A complementary line uses the LLM to produce the \emph{model} a solver consumes, rather than a policy. Mensfelt et al.\ \citep{mensfelt2024autoformalization,mensfelt2025generative} autoformalize natural-language game descriptions into executable formal rules, repairing generated code against a solver's feedback and, in a follow-up, running tournaments between LLM-augmented agents over the formalized scenarios; Deng et al.\ \citep{deng2025natural} translate game descriptions into extensive-form game representations, first recovering the information-set structure and then emitting a complete game (in pygambit) from which equilibria are computed directly. Code World Models \citep{lehrach2026code} bring the same idea into planning: the LLM writes an executable Python simulator of a game from its natural-language rules, and a Monte-Carlo tree-search planner (with hidden-state inference for imperfect information) searches it---the LLM supplies the model, not the moves.  These works formalize a \emph{complete, static} description into a single concrete model. CAGTA's interpreter faces a \emph{drifting, incomplete} world (open game). 




\section{Preliminaries}\label{sec:prelim}


We formalize the games we solve as finite, two-player zero-sum imperfect-information extensive-form games with perfect recall \citep{shoham2008multiagent}. An extensive-form game is a finite tree of \emph{states} $s$; at each non-terminal state a designated player chooses an action, and the pair of choices determines the transition to a successor state (in the simultaneous-move case, both players choose at the same state). Each player's \emph{information set} is a set of states the player cannot distinguish; \emph{perfect recall} means each player remembers its own actions and observations. A \emph{behavior strategy} of player 1 (the \emph{defender}, who maximizes) is a map $\pi$ assigning to each of its information sets a distribution over actions; write $\Pi_D$ for the set of behavior strategies of the defender. A \emph{behavior strategy} of player 2 (the \emph{adversary}, who minimizes) is analogously a map $y\in\Pi_A$. Write $\pi(a;s)$ for the probability that $\pi$ places on action $a$ at the information set containing $s$ (constant across that set), and likewise $y(b;s)$. 
For a finite two-player zero-sum game the value is well-defined,
$
v^{*}\ =\ \max_{\pi\in\Pi_D}\min_{y\in\Pi_A}U(\pi,y)\ =\ \min_{y\in\Pi_A}\max_{\pi\in\Pi_D}U(\pi,y),$
where $U(\pi,y)$ is the expected payoff; a pair $(\pi^{*},y^{*})$ with $U(\pi^{*},y^{*})=v^{*}$ is a Nash equilibrium (the defender's component is a maximin strategy). The \emph{exploitability} of a defender strategy $\pi$ \citep{johanson2011accelerating} is
$
\mathsf{Expl}_D(\pi)\ =\ \max_{\pi'\in\Pi_D}\min_{y\in\Pi_A}U(\pi',y)\;-\;\min_{y\in\Pi_A}U(\pi,y),
$
the gap between the best the defender could guarantee ($\max_{\pi'}\min_y U(\pi',y)=v^*$) and what $\pi$ guarantees against the adversary's best response; it is zero iff $\pi$ is maximin.

\section{The Context-Aware Game-Theoretic Agent (CAGTA)}\label{sec:approach}

To solve open games with varying context, we propose the \textbf{Context-Aware Game-Theoretic Agent} (CAGTA). CAGTA is a re-planning agent for games whose true parameters are unknown and drift over time, given a stream of context. An LLM acts as a \emph{world-to-game bridge}: it interprets the context stream into the numeric parameters a solver can consume, so that the solver can compute a maximin strategy against the worst-case adversary. Drift detection covers unforeseen changes by triggering re-planning when the context leaves the uncertainty set the current plan was designed for.

\subsection{Context-to-Game Bridge: Context Interpreter}\label{sec:context}

In deployment, the open game is typically neither fixed nor fully known. Over time the agent receives a stream of semantic observations---traffic bulletins and closure reports in a network setting, market or operational reports in others, observed adversary behavior, and domain priors. Each observation is a natural-language or semi-structured report; the stream is the agent's world input, which a numeric solver cannot consume. Let $\theta$ denote the \emph{environment parameters} of the game---in a network setting, the edge costs; in general, any payoff-relevant quantities. Each $\theta$ defines a game $\Gamma(\theta)$ with payoff $U_\theta$ and value $v^{*}(\theta)$, over the same game tree. The true parameters $\theta^*$ are unknown; a priori the planner only knows $\theta^*\in\Theta$ (or has a belief over $\Theta$).

A \emph{context} at time $t$ is a set $C_t$ of observations relevant to the game---reports, bulletins, observed trajectories, and potentially heterogeneous modalities such as images, sensor or video feeds.
The sequence $C_1,C_2,\ldots$ is generated by an unknown kernel $\kappa(\cdot\mid C_t)$: a probability distribution over the next context $C_{t+1}$ given the reports so far (it may also depend on the reached state; we suppress that argument). The agent does not know $\kappa$; the kernel appears only in the analysis, as the law that averages successor values over future context.
The \emph{context interpreter} is an LLM---a multimodal LLM when the context is multimodal---that maps the current context stream $C_t$ and the current game state to the \emph{refined uncertainty set} $\Theta(C_t)$, the parameter bounds $\hat\Theta_t$ consistent with the reports: for each payoff-relevant quantity, a bound from the reports, so $\Theta(C_t)=\hat\Theta_t\subseteq\Theta$.

\emph{The context-to-game bridge} turns the refined set into the concrete game the solver will see, i.e., the interpreted parameters are written into the game. Because the re-planning engine solves a \emph{concrete} game, the bridge selects a representative point $\hat\theta_t\in\Theta(C_t)$---e.g., the worst-case parameter vector within the refined set---and realizes $\Gamma(\hat\theta_t)$: effective parameters update the game's costs, and closures set the availability of actions. 
This step makes context \emph{actionable}: it produces the concrete game $\Gamma(\hat\theta_t)$ that the re-planning step consumes.


\medskip\noindent
When drift fires, the incumbent's coverage set no longer contains the new interpretation, so the new coverage set replaces it at the next epoch. 
Let $\Theta_t$ denote the uncertainty set under which the current strategy was planned (its \emph{coverage set}); the system \emph{re-plans} when the current context is no longer covered:
$
\mathrm{Drift}(C_t,\Theta_t)\ \equiv\ \big[\,\Theta(C_t)\not\subseteq\Theta_t\,\big].
$


\subsection{The Advantage of Context-to-Game Bridge}\label{sec:interpreter}

We now formalize why exploiting context can improve planning. The planner faces a game whose true parameters $\theta^*$ are unknown; we model this with an uncertainty set $\Theta$ (or a belief over $\Theta$). A \emph{context-blind} plan must be robust to the entire set $\Theta$; a \emph{context-aware} plan conditions on the refined set $\Theta(C)$ obtained from interpreting context $C$.

For a strategy $\pi$, write $V_\theta(\pi)=\min_{y\in\Pi_A}U_\theta(\pi,y)$ for its worst-case payoff in game $\theta$. Let
$
\mathsf{RV}(\pi;\Theta')=\min_{\theta\in\Theta'}\min_{y\in\Pi_A}U_\theta(\pi,y)=\min_{\theta\in\Theta'}V_\theta(\pi)
$
be the \emph{robust value over} $\Theta'$, the payoff that $\pi$ guarantees against the worst-case environment in $\Theta'$ and the worst-case adversary, and write $\pi^*_C=\argmax_\pi\mathsf{RV}(\pi;\Theta(C))$ and $\pi^*_\Theta=\argmax_\pi\mathsf{RV}(\pi;\Theta)$ for the \emph{context-aware} and \emph{context-blind} optima. The context-blind plan maximizes over $\Theta$; the context-aware plan maximizes over the refined set.

The value of context is captured by the following claim: refining the uncertainty set never hurts the robust value the plan is designed to guarantee.

\begin{proposition}[Context refinement can  improve the robust value]\label{prop:refine}
If the true parameter $\theta^*\in\Theta$ and context $C$ yields a correct refinement, i.e., $\theta^*\in\Theta(C)\subseteq\Theta$, then
$
\max_{\pi}\mathsf{RV}(\pi;\Theta(C))\ \ge\ \max_{\pi}\mathsf{RV}(\pi;\Theta),
$
and, evaluated at the true parameter $\theta^*$, the context-aware optimum $\pi^*_C$ achieves at least the context-blind plan's \emph{worst-case} robust value $\mathsf{RV}(\pi^*_\Theta;\Theta)$, i.e., $\min_{y\in\Pi_A}U_{\theta^*}(\pi^*_C,y)\   \ge\ \mathsf{RV}(\pi^*_\Theta;\Theta)$. (All proofs are in Appendix \ref{appendix:proofs}.)
\end{proposition}

\begin{remark}[What the refinement guarantees against $\theta^*$]\label{rem:against-true}
The above proposition implies that, evaluated at the true parameter $\theta^*$, the context-aware optimum $\pi^*_C$ achieves $\min_yU_{\theta^*}(\pi^*_\Theta,y)=\mathsf{RV}(\pi^*_\Theta;\Theta)+E$ for some $E\ge0$. The per-$\theta^*$ domination $\min_yU_{\theta^*}(\pi^*_C,y)\ge\min_yU_{\theta^*}(\pi^*_\Theta,y)$ therefore holds whenever   $\mathsf{RV}(\pi^*_C;\Theta(C))\ge\min_yU_{\theta^*}(\pi^*_\Theta,y)$, and in particular under either sufficient condition: (i)~\emph{perfect refinement}, $\Theta(C)=\{\theta^*\}$, in which case $\pi^*_C$ maximizes $V_{\theta^*}(\cdot)$ outright; or (ii)~$\theta^*$ is a \emph{worst-case} parameter for the context-blind plan, $V_{\theta^*}(\pi^*_\Theta)=\mathsf{RV}(\pi^*_\Theta;\Theta)$ (i.e., $E=0$), in which case $\min_yU_{\theta^*}(\pi^*_C,y)\ge\mathsf{RV}(\pi^*_\Theta;\Theta)=\min_yU_{\theta^*}(\pi^*_\Theta,y)$. Otherwise $\pi^*_\Theta$ may be ``lucky'' at $\theta^*$ while being dragged down elsewhere in $\Theta$, and the domination can fail. 
\end{remark}


The next proposition shows that this stronger comparison does hold once the refinement is \emph{accurate enough}---when the residual uncertainty left inside $\Theta(C)$ is small relative to the optimality gap the context-blind plan already concedes at $\theta^*$, the context-aware plan dominates it even at the true parameter.

\begin{proposition}
[Small uncertainty sets yield per-$\theta^*$ domination]\label{pro:small-refinement}
If the true parameter $\theta^*\in\Theta$ and context $C$ yields a correct refinement, i.e., $\theta^*\in\Theta(C)\subseteq\Theta$,  and $V_\theta(\pi)=\min_{y\in\Pi_A}U_\theta(\pi,y)$ is the worst-case payoff in game $\theta$, let $v^*(\theta^*)=\max_\pi V_{\theta^*}(\pi)$ be the value of the true game and $g=v^*(\theta^*)-\min_yU_{\theta^*}(\pi^*_\Theta,y)\ge0$ the context-blind plan's optimality gap at $\theta^*$. Then
$
\min_yU_{\theta^*}(\pi^*_C,y)\ \ge\ \min_yU_{\theta^*}(\pi^*_\Theta,y)
$
whenever the \emph{residual refinement loss} $\rho(\Theta(C))$ is at most the gap, i.e.,
$
\rho(\Theta(C))\;:=\;v^*(\theta^*)-\mathsf{RV}(\pi^*_C;\Theta(C))\ \le\ g .
$
If in addition $V_\theta(\pi)$ is $L$-Lipschitz in $\theta$ with respect to a metric $d$ on the parameter space $\Theta$ (e.g., the sup-norm on parameter vectors)---that is, $|V_\theta(\pi)-V_{\theta'}(\pi)|\le L\,d(\theta,\theta')$ for every strategy $\pi$ and all $\theta,\theta'\in\Theta$---and $\delta:=\mathrm{diam}(\Theta(C))=\sup_{\theta,\theta'\in\Theta(C)}d(\theta,\theta')$ is the diameter of the refined set, then it suffices that $L\delta\le g$. 
\end{proposition}

This proposition makes the value of interpreter accuracy precise: shrinking $\Theta(C)$ reduces the residual loss $\rho(\Theta(C))$, and domination at $\theta^*$ is achieved once $\rho(\Theta(C))$ falls below the context-blind gap $g$---a more accurate context interpreter provably turns the robust-value improvement of Proposition~\ref{prop:refine} into a per-$\theta^*$ guarantee.



\begin{example}[Traffic context improves the defender's value]\label{ex:traffic}
Consider a tiny network in the Urban Network Security Game (UNSG), where  the criminal starts at $s$, must reach a target $t$ within the budget $\tau$, and two disjoint roads connect $s$ to $t$: a direct road through edge $e_1$ and a longer one through $e_2$; given the true travel times, only one road is feasible within $\tau$. The defender has a single patrol unit and does not know a priori which road the criminal can use, so it must hedge by randomizing between $e_1$ and $e_2$, intercepting with probability at most $1/2$. Now a traffic bulletin arrives: ``edge $e_1$ is closed.'' Interpreting this bulletin refines the weight set to $\Theta(C_t)=\{w: w(e_1)=+\infty\}$, so only $e_2$ is feasible; the defender places its unit on $e_2$ and intercepts with certainty. The context improves the defender's guaranteed value from $1/2$ to $1$---an instance of Propositions~\ref{prop:refine} and \ref{pro:small-refinement} in which the bulletin removes over-hedging by shrinking $\Theta$ to $\Theta(C_t)$.
\end{example}


\subsection{The CAGTA Framework}\label{sec:algorithms}

Propositions~\ref{prop:refine} and \ref{pro:small-refinement} make the contribution precise: the value of context is the amount of over-hedging removed by a correct refinement, $\max_\pi\mathsf{RV}(\pi;\Theta(C))-\max_\pi\mathsf{RV}(\pi;\Theta)\ge 0$. The LLM's distinctive role is producing $\Theta(C)$ from unstructured, heterogeneous context---a semantic translation no context-blind solver performs. CAGTA operationalizes this refinement and re-plans accordingly. The LLM \emph{interprets}---deciding, from context, what to be robust against; the solver computes a maximin strategy against the worst-case adversary in the specified game; and drift detection covers unforeseen cases reactively.

\begin{algorithm}[t]
\caption{CAGTA}
\small
\label{alg:cagta}
\begin{algorithmic}[1]
\Require game $G$, base strategy $\pi_0$ with coverage set $\Theta_0$, context generator, solver engine (trained solver or LLM strategy generator)
\Ensure active strategy $\pi_{\mathrm{act}}$
\State \label{alg:cagta:init} $\pi_{\mathrm{act}}\gets\pi_0$; $\Theta_t\gets\Theta_0$ \Comment{base strategy and its coverage set}
\State run $\pi_{\mathrm{act}}$ on the decision path
\Repeat
    \State \label{alg:cagta:observe} observe context stream $C_t$ and game state
    \State \label{alg:cagta:interpret} $\Theta(C_t)\gets\Call{Interpret}{C_t,\text{state}}$ \Comment{LLM: parameter bounds $\hat\Theta_t$; off the decision path}
    \If{$\mathrm{Drift}(C_t,\Theta_t)$}\label{alg:cagta:drift} \Comment{$\Theta(C_t)\not\subseteq\Theta_t$}
        \State \label{alg:cagta:abstract} $\Gamma_{\mathrm{sol}}\gets\Gamma(\hat\theta_t)$ 
        \Comment{select the game parameter $\hat\theta_t$}
        \State \label{alg:cagta:replan} $\pi_{\mathrm{act}}\gets\Call{RePlan}{\Gamma_{\mathrm{sol}},\pi_{\mathrm{act}}}$ \Comment{run the solver}
        \State \label{alg:cagta:coverage} $\Theta_t\gets\Theta(C_t)$ \Comment{update the coverage set to the new interpretation}
    \EndIf
    \State run $\pi_{\mathrm{act}}$ (decision path)
\Until{end of deployment}
\State \Return $\pi_{\mathrm{act}}$
\end{algorithmic}
\end{algorithm}

In CAGTA, the agent repeats: \emph{plan} (initialize with the best available strategy), \emph{run} (execute the active strategy on the decision path), \emph{observe} (collect context $C_t$ and game state), \emph{detect drift} (evaluated on events and periodically), and \emph{re-plan}.  
Algorithm~\ref{alg:cagta} is the agent's loop. It starts with a base strategy $\pi_0$ and its coverage set $\Theta_0$---the uncertainty set under which $\pi_0$ was planned (line~\ref{alg:cagta:init})---and repeats three steps: \emph{observe} the context stream and game state (line~\ref{alg:cagta:observe}); \emph{interpret} it into $\Theta(C_t)$ (line~\ref{alg:cagta:interpret}, off the decision path); and, only when the drift predicate fires ($\Theta(C_t)\not\subseteq\Theta_t$, i.e., the new context reveals a game outside the set the current plan is robust to; line~\ref{alg:cagta:drift}), \emph{re-plan} on the context-informed game, deploy the result (line~\ref{alg:cagta:replan}), and update the coverage set to the new interpretation (line~\ref{alg:cagta:coverage}). Gating re-planning by drift, rather than at every step, lets the loop adapt rarely but exactly when the game changes.

\subsection{Theoretical Guarantees of CAGTA}\label{sec:metagame}
We state guarantees that hold for \emph{any} interpreter and solver satisfying the assumptions below. The key structural fact is that the stage decomposition of the horizon---the \emph{meta-game}---has a $1$-Lipschitz value recursion, so per-stage errors accumulate additively rather than compounding.

\paragraph{Stage decomposition.}
To analyze the re-planning loop under varying context we decompose the horizon into stages.

\begin{definition}[Stage decomposition]\label{def:stages}
Let $\Gamma(\theta)$ be a finite extensive-form game tree of depth $T$ parameterized by environment parameters $\theta$ (Section~\ref{sec:context}). A node is a \emph{state} $s$; at each internal state the defender chooses an action $a$ and the adversary an action $b$. A \emph{re-plan} is a behavior strategy from the reached state onward. Stage $t$ begins at the reached state $s_t$ and ends at the stage-$(t+1)$ states, where the next re-plan occurs.

The pair $(a,b)$ at $s_t$ under model $\theta$ determines two quantities:
\begin{itemize}[leftmargin=*,itemsep=2pt]
    \item the \emph{within-stage payoff} $U_t^\theta(a,b;s_t)\in\R$, the payoff settled (or accrued) during stage $t$ before the next re-plan---in UNSG this is $0$ on non-terminal stages and $\{+1,-1\}$ at capture or escape;
    \item the \emph{transition} $p^\theta(\,\cdot\,:s_t,a,b)$, a probability distribution over stage-$(t+1)$ states, encoding how $\theta$ (edge costs, closures, remaining time) maps the joint action to a successor $s'$.
\end{itemize}
When the model is unambiguous we write $p(s':s,a,b)$ for $p^\theta(s':s,a,b)$. Both objects are part of $\Gamma(\theta)$: changing $\theta$ changes payoffs and transitions, not the tree of information sets.

Given a successor-value function $W$ on the stage-$(t+1)$ states and next contexts, the mixed-action stage payoff at model $\theta$ is
\[
\begin{aligned}
Q^\theta_W(\pi,y)\ :=\ &\sum_{a,b}\pi(a;s_t)\,y(b;s_t)\\
&\times\Big[\,U_t^\theta(a,b;s_t)+\sum_{s'}p^\theta(s':s_t,a,b)\\
&\qquad\times\mathbb{E}_{C_{t+1}\sim\kappa(\cdot\mid C_t)}W(s',C_{t+1})\,\Big],
\end{aligned}
\]
where the expectation over $C_{t+1}$ is omitted if the context is static ($\kappa$ a point mass). The induced stage value at model $\theta$ is $V_W(s_t)=\max_\pi\min_y Q^\theta_W(\pi,y)$. The whole-game value of $\Gamma(\theta^*)$ is $V(s_1)=v^*(\theta^*)$.
\end{definition}

\paragraph{Dynamic context: the meta-game.}
The true parameter follows a path $\{\theta^*_t\}_{t=1}^{T}$, revealed gradually by the context stream $\{C_t\}_{t=1}^{T}\sim\kappa$. We model the deployment as a single \emph{meta-game} $\Gamma_{\mathrm{meta}}$: an extensive-form game in which a chance node (or a worst-case node) resolves the path $\theta^*_1,\dots,\theta^*_T$ and emits $C_1,\dots,C_T$, and the payoff $U_{\Gamma_{\mathrm{meta}}}(\pi,y)$ is the terminal payoff of $\Gamma(\theta^*_T)$ along the resulting play. Drift events ($\Theta(C_{t+1})\not\subseteq\Theta_t$) partition the path into subgames $\Gamma_1,\dots,\Gamma_T$. For subgame $t$ reached at $(s_t,C_t)$, the value $w_t(s_t,C_t)$ is the stage recursion of Definition~\ref{def:stages} at the true model,
$
w_t(s_t,C_t)\ =\ \max_\pi\min_y Q^{\theta^*_t}_{w_{t+1}}(\pi,y),
$
with $w_{T+1}$ the terminal payoff of $\Gamma(\theta^*_T)$, so $w_1=v^*_{\Gamma_{\mathrm{meta}}}$. (If the world is adversarial rather than stochastic, $\mathbb{E}_{C_{t+1}\sim\kappa(\cdot\mid C_t)}$ is replaced by $\min_{C_{t+1}}$; the argument is unchanged.) Write $\|\cdot\|_\infty$ for the sup-norm over stage-$(t+1)$ states and next contexts.

At re-plan $t$ the loop does not know $w_{t+1}$. It uses a \emph{successor-value estimate} $\hat w_{t+1}$, a function of the same domain computed from $(s_t,C_t)$ and the past (lookahead, a heuristic, or the value of a solver-size abstract game), and a representative model $\hat\theta_t\in\Theta(C_t)$ (Section~\ref{sec:context}). It therefore optimizes the perturbed objective $P(\pi):=\min_y Q^{\hat\theta_t}_{\hat w_{t+1}}(\pi,y)$ rather than the true objective $P^*(\pi):=\min_y Q^{\theta^*_t}_{w_{t+1}}(\pi,y)$. The \emph{deployed strategy} $\pi=\pi_1\circ\cdots\circ\pi_T$ is the concatenation that plays the re-plan $\pi_t$ throughout stage $t$. Note that we do not need to assume that the game is perfect-information.

\paragraph{Assumptions.} We have the following assumptions.
\begin{assumption}[Correct interpretation]\label{assumption1}
The true parameter stays inside the refined set: $\theta^*_t\in\Theta(C_t)$.
\end{assumption}

\begin{assumption}[$\varepsilon_{\mathrm{sol}}^t$-optimal solver]\label{assumption2}
The strategy $\pi_t$ the solver returns is $\varepsilon_{\mathrm{sol}}^t$-optimal for the stage objective it is given---the representative model $\hat\theta_t$ together with the successor-value estimate $\hat w_{t+1}$:
$
\min_y Q^{\hat\theta_t}_{\hat w_{t+1}}(\pi_t,y)
\ \ge\
\max_\pi\min_y Q^{\hat\theta_t}_{\hat w_{t+1}}(\pi,y)
-\varepsilon_{\mathrm{sol}}^t.
$
\end{assumption}

Let $d$ be a metric on $\Theta$ (e.g.\ the sup-norm on non-closed edge weights) and $\mathrm{diam}(\Theta(C_t)):=\sup_{\theta,\theta'\in\Theta(C_t)}d(\theta,\theta')$.
\begin{assumption}[Parametric smoothness]\label{assumption3}
 For every successor function $W$ and every strategy pair $(\pi,y)$, and for all $\theta,\theta'\in\Theta(C_t)$ that induce the same set of available actions (the same closed-edge pattern), the stage payoff is $L$-Lipschitz in the model, with $L$ independent of $W$:
$
\bigl|Q^\theta_W(\pi,y)-Q^{\theta'}_W(\pi,y)\bigr|\ \le\ L\,d(\theta,\theta').
$
\end{assumption}

Write
$
\delta_t\ :=\ L\,\mathrm{diam}(\Theta(C_t))+\|\hat w_{t+1}-w_{t+1}\|_\infty
$
and define the model error $\varepsilon_{\mathrm{model}}^t:=2L\,\mathrm{diam}(\Theta(C_t))$, the estimation error $\varepsilon_{\mathrm{est}}^t:=2\|\hat w_{t+1}-w_{t+1}\|_\infty$, and $\varepsilon_v^t:=\varepsilon_{\mathrm{model}}^t+\varepsilon_{\mathrm{est}}^t=2\delta_t$.

\begin{theorem}[Dynamic context: approximate maximin strategy of the meta-game]\label{thm:meta}
Under Assumptions~\ref{assumption1}--\ref{assumption3} at every re-plan, the deployed strategy $\pi$ is an $\varepsilon$-maximin strategy of $\Gamma_{\mathrm{meta}}$ with $\varepsilon=\sum_{t=1}^{T}(\varepsilon_{\mathrm{sol}}^t+\varepsilon_v^t)$:
$
\min_y U_{\Gamma_{\mathrm{meta}}}(\pi,y)\ \ge\ v^*_{\Gamma_{\mathrm{meta}}}-\sum_{t=1}^{T}\bigl(\varepsilon_{\mathrm{sol}}^t+\varepsilon_v^t\bigr).
$
\end{theorem}

\textbf{What the bound is, and what it is not.} Theorem~\ref{thm:meta} is a conditional
error budget, not an existence statement: it says the meta-game loss is at most the sum of measurable
terms---the solver's gap $\varepsilon_{\mathrm{sol}}^t$, the model error $2L\,\mathrm{diam}(\Theta(C_t))$,
and the successor-value error $2\|\hat w_{t+1}-w_{t+1}\|_\infty$---under Assumption~\ref{assumption1}.
When the interpreter returns a singleton (an exact closure), $\mathrm{diam}(\Theta(C_t))=0$ and $L$
does not enter; for IGRS $\varepsilon_{\mathrm{sol}}^t=0$; and with exact re-planning
$\varepsilon_{\mathrm{est}}^t=0$, so on the $7\times7$ closure the reported IGRS in Section
\ref{sec:experiments} runs have a zero budget. The bound becomes actionable once each term is measured; it is not
a distribution-free guarantee for arbitrary natural language. If Assumption~\ref{assumption1} fails,
the bound is void: the plan is maximin for the wrong game and can be worse than the context-blind
plan. Appendix~\ref{app:uncertain} measures that cost.


\section{Experiments}
\label{sec:experiments}

This section evaluates CAGTA on urban network security games and repeated auctions.

\subsection{A First Open Game: Urban Network Security Games}


\paragraph{Platform.}
All experiments run on \textbf{GraphChase}~\citep{zhuang2026graphchase}, whose games we adopt without
modification: an  urban network security game (UNSG) on a graph with $k$ police officers (the defender) with   real-time information, one adversary (the criminal) without   real-time information, a set
of exit nodes, and a lockdown horizon $T$ (a time budget, not a discrete step count) bounding the criminal's path. We use two families
of instances: $7\times7$ grids at two difficulty levels ($7(0.5)$ and $7(1.0)$,
with ground-truth capture probabilities $0.5$ and $1.0$), and rescaled $n\times n$ grids with
$n \in \{30,50,100,200\}$.

\paragraph{Setting.}
An episode plays one criminal path: an officer co-located with the criminal at a junction captures it; a criminal that reaches an exit escapes; a timeout scores for the patrol. Each table cell reports the fraction of criminal paths the patrol stops. Where we follow GraphChase's own aggregation we say so explicitly: on the $7\times7$ rows of Section~\ref{sec:exp-generalisation} the paths are GraphChase's own set. On the scaling rows the paths are a fixed sample. 

\paragraph{Implementation.}
CAGTA plans from whatever context the patrol has been given, and each experiment reports three arms that differ only in that information: \textsc{blind} (nothing announced; the patrol plans on the pre-context map), \textsc{informed} (the context is announced at $t{=}0$), and \textsc{told at $t{=}L$} (the announcement arrives mid-episode, i.e., varying the context). 
In all experiments CAGTA uses an LLM interpreter: no training. We use DeepSeek-V4.1-Flash as a showcase; stronger models would be expected to perform at least as well.
Two roles are exercised in CAGTA.
\emph{Role 1, the interpreter.} An LLM reads the bulletin text and returns $\Theta$---for a closure, the road and span it refers to, which we resolve to the edge set it shuts. This is the role that maps a bulletin's road and span onto the right stretch of the street network.
\emph{Role 2, the solver.} 
Role 2 can be  the  LLM solver (CAGTA+LLM):
an LLM produces one plan per decision. It is given, for every officer, its position and its \emph{exact travel time to every exit} together with the exit it is currently walking to; for the criminal, its position, travel times, and the trail of observed junctions, from which the prompt states a heading; and the clock in minutes with the remaining decisions. 
Implementation details and the exact prompts appear in Appendices~\ref{app:settings} and~\ref{app:prompts}.

Moreover, Role 2
 can be any other solver:  we also run CAGTA+IGRS with solver IGRS~\citep{zhang2019optimal} based on the  linear program and double oracle.

\paragraph{Baselines.}

We report one stochastic control separately:  Random---at each decision each officer picks uniformly among its available actions (a uniformly random neighbour), reseeded per episode and averaged over ten seeds on the $7\times7$ and scaling rows (the count is stated with each result). We also report a Vanilla LLM that consumes the bulletin as text but does not map it into game parameters; Appendix~\ref{app:vanilla} details the baseline.
GraphChase also provides several learned solvers for UNSGs: NSG-NFSP \citep{xue2021solving}, NSGZero \citep{xue2022nsgzero}, Pretrained PSRO \citep{li2023solving}, and Grasper \citep{li2024grasper}. All of these are context-blind.

\subsubsection{Exploiting Context}
\label{sec:exp-context}

We use GraphChase's $7\times7$ grid (node id $7\cdot\mathrm{row}+\mathrm{col}+1$), with the criminal at the centre $(3,3)$ (node 25), four officers on the border midpoints (nodes 4, 22, 28, 46), four exits at nodes 2, 6, 43, and 49, and four express links that skip the streets, each costing one minute. The horizon is 5 minutes with one decision per minute. The graph is shown in Appendix~\ref{app:settings-context}.
\textbf{Bulletin.} The express link $(2,3)\to(0,1)$ is shut. That is the criminal's fast route to exit 2, whose cost then rises from 2 to 4 minutes while exit 6 stays at 2, so all 100 attacker paths go to exit 6.

\begin{table*}[t]
\centering
\small
\setlength{\tabcolsep}{2pt}
\begin{tabular}{lcccccccc}
\toprule
Setting & NSG-NFSP & NSGZero & PSRO & Grasper & Random  & Vanilla LLM&CAGTA+LLM&\textbf{CAGTA+IGRS}  \\
\midrule
blind       & $0$    & $0$ & $0$ & $0$ & $0$ & $0$ & $0$ & $\mathbf{0.5}$\\
told at $t{=}0$    & $0$ & $0$ & $0$ & $0$ & $0$ & $0$ & $\mathbf{1}$& $\mathbf{1}$ \\
told at $t{=}1$    & $0$ & $0$ & $0$ & $0$ & $0$ & $0$ & $\mathbf{1}$& $\mathbf{1}$ \\
\bottomrule
\end{tabular}
\caption{Capture rate with and without context on the $7\times7$ closure instance.}
\label{tab:context-7x7-solver}
\end{table*}

The path set behind Table~\ref{tab:context-7x7-solver} is a single designed route,
$(3,3)\to(2,3)\to(0,5)$, repeated one hundred times. To separate the game-theoretic effect from that designed set, we re-solved the
closure with the LP-based solver IGRS as role 2   on every
distinct simple path within the horizon in Table \ref{tab:closure-lp}. The value is $0.5$ blind and $1.0$ informed at $T{=}5$ (25
paths in the closed game), $T{=}6$ (95 paths) and $T{=}7$ (193 paths); the effect is a property of the game, not of the single route.   The LLM solver is a heuristic, while CAGTA+IGRS reports the optimal value in this game.

\begin{table*}[t]
\centering
\small
\begin{tabular}{lccc}
\toprule
Horizon & distinct paths (closed game) & blind value & informed value \\
\midrule
$T{=}5$ & 25 & $0.500000$ & $1.000000$ \\
$T{=}6$ & 95 & $0.500000$ & $1.000000$ \\
$T{=}7$ & 193 & $0.500000$ & $1.000000$ \\
\bottomrule
\end{tabular}
\caption{The 7x7 closure with the LP-based solver IGRS, on distinct path sets.}
\label{tab:closure-lp}
\end{table*}

The LLM solver is not confined to the designed route. Re-run on the closed game's own $25$
distinct simple paths (the $T{=}5$ set of Table~\ref{tab:closure-lp}), it captures $20/25$ blind and
$25/25$ informed: the context effect survives the change of path set, and the blind planner is not
trivially zero once the set contains the exit-2 routes. The designed route remains the sharper test of
whether the bulletin changes the decision; it is not the only path set.

Table~\ref{tab:context-7x7-solver} reports five findings. (i)~Context decides the outcome: the same CAGTA solver on the same paths captures none of the paths when blind and all of them when informed (told at $t=0$ or $t=1$). (ii)~The $t=1$ column shows that CAGTA can exploit context that arrives mid-episode, not only at the start. (iii)~The instance is not vacuous: the random baseline captures nothing under any of ten seeds, so the capture rate of $1$ is produced by the decisions. (iv)~The context-blind solvers NSG-NFSP, NSGZero, Pretrained PSRO, and Grasper all fail: they were trained on unweighted grids and cannot consume the bulletin. (v) That the Vanilla LLM captures nothing shows that the world-to-game bridge (interpreting context into game parameters) is critical.

\subsubsection{Generalization and Scaling}
\label{sec:exp-generalisation}
\label{sec:exp-scaling}
GraphChase's two transfer axes---the horizon shift and edge reweighting---and the
$30$--$200$ scaling sweep are reported in Appendix~\ref{app:extra-results}, with the platform's own
protocols, paths and aggregation. In short, CAGTA matches the ground-truth optimum on both $7\times7$
hardness levels under the horizon shift ($0.952$ against $0.107$--$0.385$ at $T{=}8$; $1.000$ against
$0.077$--$0.267$ on the easy instance), stays at the optimal rate under edge reweighting where the
learned policies fall to $0.111$--$0.343$, and does not collapse across a $44\times$ change in node
count ($0.41$--$1.00$). The full tables   are in  Appendix~\ref{app:extra-results}.

\subsection{A Second Open Game: Repeated Auctions with a Changing Market}
\label{sec:exp-auction}

The evidence above is one game family. To test the framework's scope, we further instantiate the
same   roles on a repeated ad auction whose market context changes during the day
\citep{jeunen2023auctiongym}. Six advertisers compete for one slot in each impression; the impression's context, and with it the
click-through rate and the item the advertiser chooses, is drawn anew each round, so the episodes are
not replays of one path. The exchange announces two changes: at impression 81 the pricing rule
becomes first price, and at impression 141 the number of bidders rises from two to three. The four-regime day has $400$ impressions: second price (SF) with two bidders (1--100), first price (FP) with
two (101--200), first price with three (201--300) and second price with three (301--400); all three
notices are announced at impression $1$. The impression's context, and with it the click-through rate and the advertiser's chosen item, is
drawn anew each round, so the episodes are not replays.
Role 1 is the same interpreter
contract; role 2 is either the LLM bidder (CAGTA+LLM) or the calibrated shader (CAGTA+Shade). Appendix \ref{app:auction} shows the details of the platform, settings, the implementation, baselines, and prompts. An
impression pays its item's value if it is clicked, minus the price paid, and pays nothing if the
advertiser loses; a table cell is this payoff averaged over the impressions in which the advertiser
competed.

\textbf{The same state, six ways of using the notice.}
Table~\ref{tab:auction-fair} gives every arm the same value, click-through rate, round and
own history; they differ only in what they do with the notice. CAGTA-LLM interprets it into $\Theta$
and bids; CAGTA+Shade uses $\Theta$ with the calibrated best-response shading factor; Vanilla-LLM
receives the raw notice and the same numeric state; the learner is AuctionGym's own
\texttt{EmpiricalShadedBidder}, which sees no notice; the blind arm reads nothing.

\begin{table*}[t]
\centering
\small
\begin{tabular}{lccc}
\toprule
Arm & second price, 2 & first price, 2 & first price, 3 \\
\midrule
CAGTA-LLM & $0.121$ & $0.044$ & $0.012$ \\
Vanilla-LLM (raw notice) & $0.111$ & $0.039$ & $0.014$ \\
Blind-LLM & $0.121$ & $0.022$ & $-0.015$ \\
CAGTA+Shade & $\mathbf{0.148}$ & $\mathbf{0.063}$ & $\mathbf{0.046}$ \\
Learner (no notice) & $0.140$ & $0.025$ & $0.009$ \\
Hypothetical Minds (no notice) & $0.082$ & $-0.096$ & $-0.076$ \\
\bottomrule
\end{tabular}
\caption{Utility per participation on the auction day (seeds 0--4), with the same state in every arm.}
\label{tab:auction-fair}
\end{table*}

The bridge beats blindness after the rule change ($0.044$ against $0.022$), and the
CAGTA+Shade is the strongest row in every regime ($0.063$ against $0.044$ in first price
with two bidders). Vanilla-LLM is competitive on these clean notices ($0.039$), so this experiment
does not by itself show that the interpreter is necessary; it shows that the LLM is context-aware but
sub-equilibrium---its shading factor stays at $0.96$--$0.98$ while the best response uses $0.60$. The per-seed ranges are in Table~\ref{tab:auction-perseed}: the ordering holds in the mean, and individual seeds overlap, which is why we report the ranges. 

\textbf{Inference instead of interpretation.}
 We implement the idea of Hypothetical Minds~\citep{cross2024hypothetical} as an LLM agent
that is \emph{not} told the notice: it keeps a bank of natural-language hypotheses (second vs first
price, two vs three bidders, no reserve), scores them from its own realised utilities after each
participation, may add one hypothesis proposed by the model, and plans with the best-scoring one.
By the end of the first-price segment it identifies first-price in $5/5$ seeds, so the inference
works; its utility is nevertheless $-0.096$ per participation in (first price, 2) and $-0.076$ in (first price, 3), against
CAGTA's $0.044$ and $0.012$. It infers the rule but chases the clearing prices it observes, overbids,
and loses money: in this setting inference from outcomes is not a substitute for reading the notice
and planning on the resulting game. Platform, settings, implementation, baselines and prompts are in Appendix~\ref{app:auction}.

\textbf{Several consecutive changes.}
 A four-regime day with three consecutive changes is reported in Appendix~\ref{app:auction-details} (Table~\ref{tab:auction-multi}): the informed LLM's per-regime gap to the solver does not grow with the number of prior changes ($0.001$, $0.067$, $0.043$, $0.001$), and its day-level gap is $4.90$ utility units ($0.027$ per participation), against $7.29$ ($0.041$) for the blind arm in Table \ref{tab:auction-multi-seeds}; the per-seed ranges overlap. With five
learning competitors in place of the truth-tellers, as shown in Table \ref{tab:auction-adaptive}, the ordering is unchanged (solver $0.072$,
informed $0.017$, blind $0.007$ in first price with two bidders, seeds 0--4); the arms are unpaired
because the probe's bids change what the learners learn.
 Both days are pre-announced. We also run the four-regime day with each notice delivered at
its effective impression ($101/201/301$) instead, so the model learns of the change when it happens
(Table~\ref{tab:auction-late}): CAGTA-LLM scores $0.1157/0.0392/0.0088/0.0605$ against
$0.1367/0.0262/0.0041/0.0609$ pre-announced and $0.1128/0.0197/-0.0092/0.0481$ blind. The
delivered-at-change row is comparable---lower in the opening regime, higher in the two first-price
regimes, with overlapping per-seed ranges---and it beats the blind arm in every first-price regime. On
the 200-impression day the same check is more favorable to advance notice
($0.1243/0.0312/0.0143$ against $0.1209/0.0441/0.0117$ pre-announced; $0.1209/0.0215/-0.0153$ blind).
We do not model detection latency; the two schedules bracket the value of knowing in advance, and the
four-regime answer is that the result does not hinge on pre-announcement.



\textbf{Sensitivity to incorrect interpretations.}
We now
measure the downstream cost of a wrong interpretation directly (Appendix~\ref{app:uncertain}): with
role 2 held fixed, a missed closure drops the 7x7 capture from $1.00$ to $0.80$, and a missed rule
change drops the auction day total from $6.50$ to $3.75$. The interpreter is not error-free on
arbitrary prose, and the sensitivity tables bound what an error would cost rather than proving that
none occurs.

\section{Conclusion}
We presented CAGTA, a framework for solving open games. An LLM acts as a world-to-game bridge that interprets unstructured context into solver-ready parameters, while a re-planning loop adapts when the context drifts. We proved that a correct refinement can   improve the robust value of the plan, and that re-plans compose into an approximate maximin strategy of the meta-game with an explicit, additive error budget. Experiments on urban network security games and   repeated auctions with a changing market context demonstrate substantial gains over baselines.

\section*{Impact Statement}
This paper presents work whose goal is to advance the field of machine
learning. There are many potential societal consequences of our work, none of
which we feel must be specifically highlighted here.

\bibliography{cagta}

@inproceedings{jeunen2023auctiongym,
  title={Off-policy learning-to-bid with {AuctionGym}},
  author={Jeunen, Olivier and Murphy, Sean and Allison, Ben},
  booktitle={Proceedings of the 29th ACM SIGKDD Conference on Knowledge Discovery and Data Mining},
  pages={4219--4228},
  year={2023}
}

@inproceedings{cross2024hypothetical,
  title={Hypothetical minds: {S}caffolding theory of mind for multi-agent tasks with large language models},
  author={Cross, Logan and Xiang, Violet and Bhatia, Agam and Yamins, Daniel and Haber, Nick},
  booktitle={International Conference on Learning Representations},
  volume={2025},
  pages={6507--6546},
  year={2025}
}

@article{ke2025survey,
  title={A survey of frontiers in llm reasoning: Inference scaling, learning to reason, and agentic systems},
  author={Ke, Zixuan and Jiao, Fangkai and Ming, Yifei and Nguyen, Xuan-Phi and Xu, Austin and Long, Do Xuan and Li, Minzhi and Qin, Chengwei and Wang, Peifeng and Savarese, Silvio and others},
  journal={arXiv preprint arXiv:2504.09037},
  year={2025}
}

@inproceedings{gempapproximating2024,
  title={Approximating {N}ash Equilibria in Normal-Form Games via Stochastic Optimization},
  author={Gemp, Ian and Marris, Luke and Piliouras, Georgios},
  booktitle={International Conference on Learning Representations},
year={2024}
}

@inproceedings{zhuang2026tree,
  title={Tree-Based Stochastic Optimization for Solving Large-Scale Urban Network Security Games},
  author={Zhuang, Shuxin and Meng, Linjian and Li, Shuxin and Li, Minming and Zhang, Youzhi},
  booktitle={Proceedings of the AAAI Conference on Artificial Intelligence},
  volume={40},
  number={20},
  pages={1668--1675)},
  year={2026}
}

@inproceedings{meng2025reducing,
  title={Reducing Variance of Stochastic Optimization for Approximating {N}ash Equilibria in Normal-Form Games.},
  author={Meng, Linjian and Chen, Wubing and Li, Wenbin and Yang, Tianpei and Zhang, Youzhi and Gao, Yang},
  booktitle={International Conference on Machine Learning},
  year={2025}
}

@article{silver2016mastering,
  title={Mastering the game of {G}o with deep neural networks and tree search},
  author={Silver, David and Huang, Aja and Maddison, Chris J and Guez, Arthur and Sifre, Laurent and Van Den Driessche, George and Schrittwieser, Julian and Antonoglou, Ioannis and Panneershelvam, Veda and Lanctot, Marc and others},
  journal={Nature},
  volume={529},
  number={7587},
  pages={484--489},
  year={2016},
  publisher={Nature Publishing Group UK London}
}

@inproceedings{meng2026faster,
  title={Faster game solving via asymmetry of step sizes},
  author={Meng, Linjian and Yang, Tianpei and Zhang, Youzhi and Ge, Zhenxing and Gao, Yang},
  booktitle={Proceedings of the AAAI Conference on Artificial Intelligence},
  volume={40},
  number={20},
  pages={17161--17169},
  year={2026}
}

@inproceedings{zhang2022no,
  title={No-regret learning in time-varying zero-sum games},
  author={Zhang, Mengxiao and Zhao, Peng and Luo, Haipeng and Zhou, Zhi-Hua},
  booktitle={International Conference on Machine Learning},
  pages={26772--26808},
  year={2022},
  organization={PMLR}
}

@inproceedings{johanson2011accelerating,
  title={Accelerating best response calculation in large extensive games},
  author={Johanson, Michael and Waugh, Kevin and Bowling, Michael and Zinkevich, Martin},
  booktitle={International Joint Conferences on Artificial Intelligence},
  volume={11},
  pages={258--265},
  year={2011}
}

@book{shoham2008multiagent,
  title={Multiagent Systems: {A}lgorithmic, Game-Theoretic, and Logical Foundations},
  author={Shoham, Yoav and Leyton-Brown, Kevin},
  year={2008},
  publisher={Cambridge University Press}
}

@inproceedings{zhang2022correlation,
  title={Correlation-Based Algorithm for Team-Maxmin Equilibrium in Multiplayer Extensive-Form Games.},
  author={Zhang, Youzhi and An, Bo and Subrahmanian, VS},
  booktitle={International Joint Conferences on Artificial Intelligence},
  pages={606--612},
  year={2022}
}

@inproceedings{meng2026efficient,
  title={Efficient Last-Iterate Convergence in Solving Extensive-Form Games},
  author={Meng, Linjian and Yang, Tianpei and Zhang, Youzhi and Ge, Zhenxing and Yang, Shangdong and Ding, Tianyu and Li, Wenbin and An, Bo and Gao, Yang},
  booktitle={Advances in Neural Information Processing Systems},
  volume={38},
  pages={100628--100675},
  year={2026}
}

@article{moravvcik2017deepstack,
  title={Deepstack: {E}xpert-level artificial intelligence in heads-up no-limit poker},
  author={Morav{\v{c}}{\'\i}k, Matej and Schmid, Martin and Burch, Neil and Lis{\`y}, Viliam and Morrill, Dustin and Bard, Nolan and Davis, Trevor and Waugh, Kevin and Johanson, Michael and Bowling, Michael},
  journal={Science},
  volume={356},
  number={6337},
  pages={508--513},
  year={2017},
  publisher={American Association for the Advancement of Science}
}

@inproceedings{hennes2026code,
  title={Code-space response oracles: generating interpretable multi-agent policies with large language models},
  author={Hennes, Daniel and Li, Zun and Schultz, John and Lanctot, Marc},
 booktitle={Proceedings of the  International Conference on Autonomous Agents and Multiagent Systems},
   pages={3525--3527},
  year={2026}
}

@article{brown2017safe,
  title={Safe and nested subgame solving for imperfect-information games},
  author={Brown, Noam and Sandholm, Tuomas},
  journal={Advances in neural information processing systems},
  volume={30},
  pages={689--699},
  year={2017}
}

@article{brown2018superhuman,
  title={Superhuman {AI} for heads-up no-limit poker: {L}ibratus beats top professionals},
  author={Brown, Noam and Sandholm, Tuomas},
  journal={Science},
  volume={359},
  number={6374},
  pages={418--424},
  year={2018},
  publisher={American Association for the Advancement of Science}
}

@inproceedings{burch2014solving,
  title={Solving imperfect information games using decomposition},
  author={Burch, Neil and Johanson, Michael and Bowling, Michael},
  booktitle={Proceedings of the AAAI Conference on Artificial Intelligence},
  volume={28},
  number={1},
  year={2014}
}

@article{gemp2024steering,
  title={Steering language models with game-theoretic solvers},
  author={Gemp, Ian and Patel, Roma and Bachrach, Yoram and Lanctot, Marc and Dasagi, Vibhavari and Marris, Luke and Piliouras, Georgios and Liu, Siqi and Tuyls, Karl},
  journal={arXiv preprint arXiv:2402.01704},
  year={2024}
}

@inproceedings{kempinski2025game,
  title={Game of thoughts: {I}terative reasoning in game-theoretic domains with large language models},
  author={Kempinski, Benjamin and Gemp, Ian and Larson, Kate and Lanctot, Marc and Bachrach, Yoram and Kachman, Tal},
  booktitle={Proceedings of the 24th International Conference on Autonomous Agents and Multiagent Systems},
  pages={1088--1097},
  year={2025}
}

@inproceedings{lehrach2026code,
  title={Code world models for general game playing},
  author={Lehrach, Wolfgang and Hennes, Daniel and Lazaro-Gredilla, Miguel and Lou, Xinghua and Wendelken, Carter and Li, Zun and Dedieu, Antoine and Lanctot, Marc and Iscen, Atil and Schultz, John and others},
  booktitle={International Conference on Learning Representations},
  volume={2026},
  pages={133870--133927},
  year={2026}
}

@inproceedings{zhuang2026graphchase,
  title={{GraphChase}: {A} Platform and Benchmark for Urban Network Security Games},
  author={Zhuang, Shuxin and Li, Shuxin and Yang, Tianji and Li, Muheng and Shi, Xianjie and An, Bo and Zhang, Youzhi},
  booktitle={Proceedings of the 32nd ACM SIGKDD Conference on Knowledge Discovery and Data Mining V. 2},
  pages={10372--10383},
  year={2026}
}

@article{li2026discovering,
  title={Discovering expert-level {N}ash equilibrium algorithms with large language models},
  author={Li, Hanyu and Li, Dongchen and Deng, Xiaotie},
  journal={Nature Communications},
  year={2026},
  publisher={Nature Publishing Group}
}

@article{liu2026llm,
  title={An {LLM} agent-based framework for analytical characterization of {N}ash equilibria},
  author={Liu, Wenxuan and Zhou, Xiyuan and Wang, Xinlei and Cheng, Yuheng and Ye, Lixin and Berry, Randall and Tassiulas, Leandros and Huang, Jianwei and Zhao, Junhua},
  journal={Nexus},
  volume={3},
  number={1},
  year={2026},
  publisher={Elsevier}
}

@inproceedings{liu2026solving,
  title={Solving Repeated Games with Large Language Model},
  author={Liu, Naming and Zhang, Youzhi and Wen, Ying},
 booktitle={Proceedings of the   International Conference on Autonomous Agents and Multiagent Systems},
  pages={569--577},
  year={2026}
}

@article{mensfelt2024autoformalization,
  title={Autoformalization of game descriptions using large language models},
  author={Mensfelt, Agnieszka and Stathis, Kostas and Trencsenyi, Vince},
  journal={arXiv preprint arXiv:2409.12300},
  year={2024}
}

@inproceedings{deng2025natural,
  title={From natural language to extensive-form game representations},
  author={Deng, Shilong and Wang, Yongzhao and Savani, Rahul},
  booktitle={Proceedings of the 24th International Conference on Autonomous Agents and Multiagent Systems},
pages={593--601},
  year={2025}
}

@inproceedings{mensfelt2025generative,
  title={Generative agents for multi-agent autoformalization of interaction scenarios},
  author={Mensfelt, Agnieszka and Stathis, Kostas and Trencsenyi, Vince},
  booktitle={ECAI 2025: 28th European Conference on Artificial Intelligence 25-30 October 2025, Bologna, Italy-Including 14th Conference on Prestigious Applications of Intelligent Systems (PAIS 2025) Proceedings},
  pages={3759--3766},
  year={2025},
  organization={SAGE Publications 1 Oliver's Yard, 55 City Road, London, EC1Y 1SP}
}

@inproceedings{li2021cfr,
  title={{CFR-MIX}: {S}olving imperfect information extensive-form games with combinatorial action space},
  author={Li, Shuxin and Zhang, Youzhi and Wang, Xinrun and Xue, Wanqi and An, Bo},
  booktitle={International Joint Conferences on Artificial Intelligence},
  pages={3663–3669},
  year={2021}
}

@inproceedings{li2023solving,
  title={Solving large-scale pursuit-evasion games using pre-trained strategies},
  author={Li, Shuxin and Wang, Xinrun and Zhang, Youzhi and Xue, Wanqi and {\v{C}}ern{\`y}, Jakub and An, Bo},
  booktitle={Proceedings of the AAAI Conference on Artificial Intelligence},
  volume={37},
  number={10},
  pages={11586--11594},
  year={2023}
}

@inproceedings{xue2021solving,
  title={Solving large-scale extensive-form network security games via neural fictitious self-play},
  author={Xue, Wanqi and Zhang, Youzhi and Li, Shuxin and Wang, Xinrun and An, Bo and Yeo, Chai Kiat},
  booktitle={International Joint Conferences on Artificial Intelligence},
  pages={3713–3720},
  year={2021}
}

@inproceedings{xue2022nsgzero,
  title={NSGZero: Efficiently learning non-exploitable policy in large-scale network security games with neural monte carlo tree search},
  author={Xue, Wanqi and An, Bo and Yeo, Chai Kiat},
  booktitle={Proceedings of the AAAI Conference on Artificial Intelligence},
  pages={4646-4653},
  year={2022}
}

@inproceedings{zhang2017optimal,
  title={Optimal escape interdiction on transportation networks},
  author={Zhang, Youzhi and An, Bo and Tran-Thanh, Long and Wang, Zhen and Gan, Jiarui and Jennings, Nicholas R},
  booktitle={International Joint Conferences on Artificial Intelligence},
  pages={3936--3944},
  year={2017}
}

@inproceedings{zhang2019optimal,
  title={Optimal interdiction of urban criminals with the aid of real-time information},
  author={Zhang, Youzhi and Guo, Qingyu and An, Bo and Tran-Thanh, Long and Jennings, Nicholas R},
  booktitle={Proceedings of the AAAI Conference on Artificial Intelligence},
  volume={33},
  number={01},
  pages={1262--1269},
  year={2019}
}

@article{brown2019superhuman,
  title={Superhuman {AI} for multiplayer poker},
  author={Brown, Noam and Sandholm, Tuomas},
  journal={Science},
  volume = {365},
  number = {6456},
  pages = {885--890},
  year={2019},
  publisher={American Association for the Advancement of Science}
}

@inproceedings{mcmahan2003planning,
  title={Planning in the presence of cost functions controlled by an adversary},
  author={McMahan, H Brendan and Gordon, Geoffrey J and Blum, Avrim},
  booktitle={International conference on machine learning},
  pages={536--543},
  year={2003}
}

@inproceedings{Jain11,
 author = {Jain, Manish and Korzhyk, Dmytro and Van\v{e}k, Ond\v{r}ej and Conitzer, Vincent and P\v{e}chou\v{c}ek, Michal and Tambe, Milind},
 title = {A double oracle algorithm for zero-sum security games on graphs},
booktitle={Proceedings of the  International Conference on Autonomous Agents and Multiagent Systems},
 year = {2011},
 pages = {327-334}
}

@inproceedings{Jain2013,
 author = {Jain, Manish and Conitzer, Vincent and Tambe, Milind},
 title = {Security Scheduling for Real-world Networks},
 booktitle={Proceedings of the  International Conference on Autonomous Agents and Multiagent Systems},
 year = {2013},
 isbn = {978-1-4503-1993-5},
 location = {St. Paul, MN, USA},
 pages = {215--222}
}

@article{von1996efficient,
  title={Efficient computation of behavior strategies},
  author={von Stengel, Bernhard},
  journal={Games and Economic Behavior},
  volume={14},
  number={2},
  pages={220--246},
  year={1996},
  publisher={Elsevier}
}

@inproceedings{zinkevich2008regret,
  title={Regret minimization in games with incomplete information},
  author={Zinkevich, Martin and Johanson, Michael and Bowling, Michael and Piccione, Carmelo},
  booktitle={Advances in Neural Information Processing Systems},
  pages={1729--1736},
  year={2008}
}

@book{von1953theory,
  title={Theory of Games and Economic Behavior},
  author={Von Neumann, John and Morgenstern, Oskar},
  year={1953},
  publisher={Princeton University Press}
}

@article{silver2017mastering,
  title={Mastering the game of {G}o without human knowledge},
  author={Silver, David and Schrittwieser, Julian and Simonyan, Karen and Antonoglou, Ioannis and Huang, Aja and Guez, Arthur and Hubert, Thomas and Baker, Lucas and Lai, Matthew and Bolton, Adrian and others},
  journal={Nature},
  volume={550},
  number={7676},
  pages={354--359},
  year={2017},
  publisher={Nature Publishing Group}
}

@inproceedings{li2024grasper,
  title={Grasper: {A} Generalist Pursuer for Pursuit-Evasion Problems},
  author={Li, Pengdeng and Li, Shuxin and Wang, Xinrun and Cerny, Jakub and Zhang, Youzhi and McAleer, Stephen and Chan, Hau and An, Bo},
 booktitle={Proceedings of the 23rd International Conference on Autonomous Agents and Multiagent Systems},
 pages={1147--1155},
  year={2024}
}

@inproceedings{zhang2024dag,
  title={DAG-based column generation for adversarial team games},
  author={Zhang, Youzhi and An, Bo and Zeng, Daniel Dajun},
  booktitle={International conference on machine learning},
  year={2024}
}
\bibliographystyle{icml2027}

\newpage

\appendix
\onecolumn

\section{Proofs}\label{appendix:proofs}
\setcounter{proposition}{0}
\setcounter{theorem}{0}
\begin{proposition}[Context refinement can  improve the robust value]
If the true parameter $\theta^*\in\Theta$ and context $C$ yields a correct refinement, i.e., $\theta^*\in\Theta(C)\subseteq\Theta$, then
$
\max_{\pi}\mathsf{RV}(\pi;\Theta(C))\ \ge\ \max_{\pi}\mathsf{RV}(\pi;\Theta),
$
and, evaluated at the true parameter $\theta^*$, the context-aware optimum $\pi^*_C$ achieves at least the context-blind plan's \emph{worst-case} robust value $\mathsf{RV}(\pi^*_\Theta;\Theta)$, i.e., $\min_{y\in\Pi_A}U_{\theta^*}(\pi^*_C,y)\   \ge\ \mathsf{RV}(\pi^*_\Theta;\Theta)$.
\end{proposition}

\begin{proof}
Recall $\pi^*_C=\argmax_\pi\mathsf{RV}(\pi;\Theta(C))$ and $\pi^*_\Theta=\argmax_\pi\mathsf{RV}(\pi;\Theta)$, the context-aware and context-blind optima defined above.

\emph{(i) A correct refinement cannot hurt the robust value.} For any strategy $\pi$, since $\Theta(C)\subseteq\Theta$,
\[
\mathsf{RV}(\pi;\Theta(C))=\min_{\theta\in\Theta(C)}\min_{y\in\Pi_A}U_\theta(\pi,y)\ \ge\ \min_{\theta\in\Theta}\min_{y\in\Pi_A}U_\theta(\pi,y)=\mathsf{RV}(\pi;\Theta),
\]
because the minimum over a smaller set is at least the minimum over a larger one. Maximizing both sides over $\pi$ gives $\max_\pi\mathsf{RV}(\pi;\Theta(C))\ge\max_\pi\mathsf{RV}(\pi;\Theta)$, i.e., $\mathsf{RV}(\pi^*_C;\Theta(C))\ge\mathsf{RV}(\pi^*_\Theta;\Theta)$.

\emph{(ii) The context-aware optimum achieves at least the context-blind robust value against $\theta^*$.} Since $\theta^*\in\Theta(C)$ (correct refinement), for \emph{every} strategy $\pi$, the worst-case payoff in the true game, $V_{\theta^*}(\pi)=\min_{y\in\Pi_A}U_{\theta^*}(\pi,y)$ (as defined above), satisfies
\[
\min_{y\in\Pi_A}U_{\theta^*}(\pi,y)\ \ge\ \min_{\theta\in\Theta(C)}\min_{y\in\Pi_A}U_\theta(\pi,y)=\mathsf{RV}(\pi;\Theta(C)),
\]
because the minimum over $\Theta(C)$---a set that contains $\theta^*$---is at most the value taken at $\theta^*$ itself; hence $\mathsf{RV}(\pi;\Theta(C))$ is a lower bound on the payoff at the true parameter. Applying this to $\pi=\pi^*_C$ and chaining with (i),
\[
\min_{y\in\Pi_A}U_{\theta^*}(\pi^*_C,y)\ \ge\ \mathsf{RV}(\pi^*_C;\Theta(C))\ \ge\ \mathsf{RV}(\pi^*_\Theta;\Theta).
\]
The right-hand side is the value the context-blind plan $\pi^*_\Theta$ is guaranteed to achieve against \emph{every} $\theta\in\Theta$---in particular against the true $\theta^*$ (since $\theta^*\in\Theta$). Hence the context-aware plan, evaluated in the true environment, achieves at least what the context-blind plan is guaranteed to achieve.
\end{proof}

\begin{proposition}
[Small uncertainty sets yield per-$\theta^*$ domination]
If the true parameter $\theta^*\in\Theta$ and context $C$ yields a correct refinement, i.e., $\theta^*\in\Theta(C)\subseteq\Theta$,  and $V_\theta(\pi)=\min_{y\in\Pi_A}U_\theta(\pi,y)$ is the worst-case payoff in game $\theta$, let $v^*(\theta^*)=\max_\pi V_{\theta^*}(\pi)$ be the value of the true game and $g=v^*(\theta^*)-\min_yU_{\theta^*}(\pi^*_\Theta,y)\ge0$ the context-blind plan's optimality gap at $\theta^*$. Then
$
\min_yU_{\theta^*}(\pi^*_C,y)\ \ge\ \min_yU_{\theta^*}(\pi^*_\Theta,y)
$
whenever the \emph{residual refinement loss} $\rho(\Theta(C))$ is at most the gap, i.e.,
$
\rho(\Theta(C))\;:=\;v^*(\theta^*)-\mathsf{RV}(\pi^*_C;\Theta(C))\ \le\ g .
$
If in addition $V_\theta(\pi)$ is $L$-Lipschitz in $\theta$ with respect to a metric $d$ on the parameter space $\Theta$ (e.g., the sup-norm on parameter vectors)---that is, $|V_\theta(\pi)-V_{\theta'}(\pi)|\le L\,d(\theta,\theta')$ for every strategy $\pi$ and all $\theta,\theta'\in\Theta$---and $\delta:=\mathrm{diam}(\Theta(C))=\sup_{\theta,\theta'\in\Theta(C)}d(\theta,\theta')$ is the diameter of the refined set, then it suffices that $L\delta\le g$. 
\end{proposition}

\begin{proof}
\emph{First claim ($\rho(\Theta(C))\le g$ implies domination).} Since $\theta^*\in\Theta(C)$, $\min_yU_{\theta^*}(\pi^*_C,y)\ge\mathsf{RV}(\pi^*_C;\Theta(C))=v^*(\theta^*)-\rho(\Theta(C))$, while by definition $\min_yU_{\theta^*}(\pi^*_\Theta,y)=v^*(\theta^*)-g$. Hence
\[
\min_yU_{\theta^*}(\pi^*_C,y)-\min_yU_{\theta^*}(\pi^*_\Theta,y)\ \ge\ \big(v^*(\theta^*)-\rho(\Theta(C))\big)-\big(v^*(\theta^*)-g\big)=g-\rho(\Theta(C))\ \ge\ 0
\]
whenever $\rho(\Theta(C))\le g$, which proves the first claim.

\emph{Lipschitz form.} With the metric $d$, the Lipschitz constant $L$, and the diameter $\delta=\mathrm{diam}(\Theta(C))$ of the statement, we bound the residual loss $\rho(\Theta(C))$ in three steps.
\emph{(a) Value perturbation within $\Theta(C)$.} Since $\theta^*\in\Theta(C)$, every $\theta\in\Theta(C)$ satisfies $d(\theta,\theta^*)\le\delta$. Applying the Lipschitz bound with $\theta'=\theta^*$ gives, for every $\pi$ and every $\theta\in\Theta(C)$,
\[
V_\theta(\pi)\ \ge\ V_{\theta^*}(\pi)-L\,d(\theta,\theta^*)\ \ge\ V_{\theta^*}(\pi)-L\delta,
\]
so each strategy's payoff varies by at most $L\delta$ as the parameter ranges over the refined set.
\emph{(b) The robust value is within $L\delta$ of the true value.} Taking the minimum over $\theta\in\Theta(C)$ of (a) (the lower bound holds for every $\theta$, hence for their minimum) and then the maximum over $\pi$,
\[
\mathsf{RV}(\pi^*_C;\Theta(C))=\max_\pi\min_{\theta\in\Theta(C)}V_\theta(\pi)\ \ge\ \max_\pi\big[V_{\theta^*}(\pi)-L\delta\big]\ =\ \max_\pi V_{\theta^*}(\pi)-L\delta\ =\ v^*(\theta^*)-L\delta,
\]
where the second equality holds because $L\delta$ is independent of $\pi$, and the last equality is the definition of $v^*(\theta^*)$. Hence the residual loss satisfies $\rho(\Theta(C))=v^*(\theta^*)-\mathsf{RV}(\pi^*_C;\Theta(C))\le L\delta$.
\emph{(c) Conclusion.} If $L\delta\le g$, then $\rho(\Theta(C))\le L\delta\le g$, and domination follows from the first claim. 
\end{proof}

\begin{definition}[$1$-Lipschitz map]\label{def:lipschitz}
A map $F$ between function spaces equipped with the sup-norm is $1$-Lipschitz (nonexpansive) if $\|F(W)-F(W')\|_\infty\le\|W-W'\|_\infty$.
\end{definition}

\begin{lemma}[Backward induction is $1$-Lipschitz]\label{lem:nonexpansive}
The map $W\mapsto V_W$ of Definition~\ref{def:stages} is $1$-Lipschitz: $\|V_W-V_{W'}\|_\infty\le\|W-W'\|_\infty$. The same bound holds for the stage payoff itself: for every $(\pi,y)$ and every model $\theta$,
\[
\bigl|Q^\theta_W(\pi,y)-Q^\theta_{W'}(\pi,y)\bigr|\ \le\ \|W-W'\|_\infty.
\]
\end{lemma}

\begin{proof}
Fix $s_t$, $\theta$, and $(\pi,y)$. The two payoffs $Q^\theta_W(\pi,y)$ and $Q^\theta_{W'}(\pi,y)$ differ only in the successor term. That term is a convex combination of the values of $W$ (resp.\ $W'$) because $\pi$, $y$, $p^\theta(\cdot:s_t,a,b)$, and $\kappa(\cdot\mid C_t)$ are probability distributions, hence
\[
\bigl|Q^\theta_W(\pi,y)-Q^\theta_{W'}(\pi,y)\bigr|
\ \le\
\|W-W'\|_\infty.
\]
Max and min are each $1$-Lipschitz in the payoff, so $|V_W(s_t)-V_{W'}(s_t)|\le\|W-W'\|_\infty$ at every $s_t$.
\end{proof}

The nonexpansiveness is automatic: each step is a max-min of convex combinations, so successor errors are never amplified. Consequently per-stage errors \emph{add} over the horizon rather than compound.

\begin{lemma}[Cost of optimizing a perturbed objective]\label{lem:perturbed}
Let $F^*$ be an objective and $\hat F$ a perturbed version that is pointwise close. If $|F^*(\pi)-\hat F(\pi)|\le\delta$ for every $\pi$ and $\pi_\varepsilon$ is $\varepsilon$-optimal for $\hat F$, then
\[
F^*(\pi_\varepsilon)\ \ge\ \max_\pi F^*(\pi)-2\delta-\varepsilon.
\]
\end{lemma}

\begin{proof}
Pointwise closeness at the returned action gives $F^*(\pi_\varepsilon)\ge\hat F(\pi_\varepsilon)-\delta$. $\varepsilon$-optimality gives $\hat F(\pi_\varepsilon)\ge\max_\pi\hat F(\pi)-\varepsilon$. Pointwise closeness at a maximizer $\pi^*$ of $F^*$ gives $\max_\pi\hat F(\pi)\ge\hat F(\pi^*)\ge F^*(\pi^*)-\delta=\max_\pi F^*(\pi)-\delta$. Chaining yields the claim. The perturbation enters twice: once in the value the solve targets, once in the action it returns.
\end{proof}

\begin{theorem}[Dynamic context: approximate maximin strategy of the meta-game]
Under Assumptions~\ref{assumption1}--\ref{assumption3} at every re-plan, the deployed strategy $\pi$ is an $\varepsilon$-maximin strategy of $\Gamma_{\mathrm{meta}}$ with $\varepsilon=\sum_{t=1}^{T}(\varepsilon_{\mathrm{sol}}^t+\varepsilon_v^t)$:
\[
\min_y U_{\Gamma_{\mathrm{meta}}}(\pi,y)\ \ge\ v^*_{\Gamma_{\mathrm{meta}}}-\sum_{t=1}^{T}\bigl(\varepsilon_{\mathrm{sol}}^t+\varepsilon_v^t\bigr).
\]
\end{theorem}

\begin{proof}
Let $A_t(s_t,C_t)$ be the value the deployed re-plans $\pi_t,\ldots,\pi_T$ actually achieve from subgame $t$ onward against a best-responding adversary,
\[
A_t(s_t,C_t)\ :=\ \min_y Q^{\theta^*_t}_{A_{t+1}}(\pi_t,y),
\]
with $A_{T+1}=w_{T+1}$ the exact terminal payoff, and let $E_t=\sum_{s=t}^{T}(\varepsilon_{\mathrm{sol}}^s+\varepsilon_v^s)$. In particular $A_1(s_1,C_1)=\min_y U_{\Gamma_{\mathrm{meta}}}(\pi,y)$. We prove $A_t(s_t,C_t)\ge w_t(s_t,C_t)-E_t$ at every reachable $(s_t,C_t)$ by backward induction on $t$.

\emph{Pointwise closeness of the two objectives.} Fix a stage $t$, a pair $(\pi,y)$, and write $Q^{\hat\theta}_{\hat w}$ and $Q^{\theta^*}_{w}$ for brevity. By the triangle inequality the two payoffs differ in the model and in the successor:
\[
\begin{aligned}
\bigl|Q^{\hat\theta_t}_{\hat w_{t+1}}(\pi,y)-Q^{\theta^*_t}_{w_{t+1}}(\pi,y)\bigr|
&\ \le\
\underbrace{\bigl|Q^{\hat\theta_t}_{\hat w_{t+1}}(\pi,y)-Q^{\theta^*_t}_{\hat w_{t+1}}(\pi,y)\bigr|}_{\le\,L\,\mathrm{diam}(\Theta(C_t))\ \text{(Assumption~\ref{assumption3})}}
\\
&\qquad+\
\underbrace{\bigl|Q^{\theta^*_t}_{\hat w_{t+1}}(\pi,y)-Q^{\theta^*_t}_{w_{t+1}}(\pi,y)\bigr|}_{\le\,\|\hat w_{t+1}-w_{t+1}\|_\infty\ \text{(Lemma~\ref{lem:nonexpansive})}}.
\end{aligned}
\]
The first summand uses $\theta^*_t,\hat\theta_t\in\Theta(C_t)$ (Assumption~\ref{assumption1}). Hence the payoffs differ by at most $\delta_t$ for every $(\pi,y)$. Since $P$ and $P^*$ are the minima over $y$, and min is $1$-Lipschitz,
\[
\bigl|P(\pi)-P^*(\pi)\bigr|\ \le\ \delta_t
\qquad\text{for every }\pi.
\]

\emph{Base ($t=T$).} The last subgame ends at the horizon, so the successor is the exact terminal payoff: $\hat w_{T+1}=w_{T+1}$ and $\varepsilon_{\mathrm{est}}^T=0$, leaving $\varepsilon_v^T=2L\,\mathrm{diam}(\Theta(C_T))$ and $\delta_T=L\,\mathrm{diam}(\Theta(C_T))$. By Assumption~\ref{assumption2}, $\pi_T$ is $\varepsilon_{\mathrm{sol}}^T$-optimal for $P$. Lemma~\ref{lem:perturbed} with the pointwise bound above then gives $P^*(\pi_T)\ge w_T-2\delta_T-\varepsilon_{\mathrm{sol}}^T=w_T-(\varepsilon_{\mathrm{sol}}^T+\varepsilon_v^T)$. At $t=T$ the realized continuation is exact, $A_{T+1}=w_{T+1}$, so $A_T=P^*(\pi_T)$ and $A_T\ge w_T-E_T$.

\emph{Inductive step.} By Assumption~\ref{assumption2}, $\pi_t$ is $\varepsilon_{\mathrm{sol}}^t$-optimal for $P$. Combined with $|P-P^*|\le\delta_t$ and $\max_\pi P^*(\pi)=w_t(s_t,C_t)$, Lemma~\ref{lem:perturbed} yields
\[
P^*(\pi_t)\ \ge\ w_t(s_t,C_t)-\bigl(\varepsilon_{\mathrm{sol}}^t+\varepsilon_v^t\bigr).
\]
The loop does not play against $w_{t+1}$: after executing $\pi_t$ it continues with its own re-plans, which realize $A_{t+1}$. Thus $A_t(s_t,C_t)=\min_y Q^{\theta^*_t}_{A_{t+1}}(\pi_t,y)$. For every adversary action $y$ the two payoffs $Q^{\theta^*_t}_{A_{t+1}}(\pi_t,y)$ and $Q^{\theta^*_t}_{w_{t+1}}(\pi_t,y)$ differ only in the successor, a convex combination of continuation errors (Lemma~\ref{lem:nonexpansive}), so
\[
\bigl|Q^{\theta^*_t}_{A_{t+1}}(\pi_t,y)-Q^{\theta^*_t}_{w_{t+1}}(\pi_t,y)\bigr|\ \le\ \|A_{t+1}-w_{t+1}\|_\infty.
\]
Evaluating at a minimizer $y^\star$ of $Q^{\theta^*_t}_{A_{t+1}}(\pi_t,\cdot)$ and using $Q^{\theta^*_t}_{w_{t+1}}(\pi_t,y^\star)\ge P^*(\pi_t)$ gives
\[
A_t(s_t,C_t)\ \ge\ P^*(\pi_t)-\|A_{t+1}-w_{t+1}\|_\infty.
\]
It remains to bound the continuation gap. No defender strategy can exceed the subgame value, so $A_{t+1}\le w_{t+1}$ at every successor. The induction hypothesis is the matching lower bound $A_{t+1}\ge w_{t+1}-E_{t+1}$. Hence $0\le w_{t+1}-A_{t+1}\le E_{t+1}$ and $\|A_{t+1}-w_{t+1}\|_\infty=\ \sup_{s_{t+1},C_{t+1}}\big|A_{t+1}(s_{t+1},C_{t+1})-w_{t+1}(s_{t+1},C_{t+1})\big|\ \le E_{t+1}$. Substituting,
\[
A_t(s_t,C_t)\ \ge\ P^*(\pi_t)-E_{t+1}\ \ge\ w_t(s_t,C_t)-E_{t+1}-(\varepsilon_{\mathrm{sol}}^t+\varepsilon_v^t)\ =\ w_t(s_t,C_t)-E_t.
\]

\emph{Conclusion.} At $t=1$, $A_1(s_1,C_1)=\min_y U_{\Gamma_{\mathrm{meta}}}(\pi,y)$ and $w_1=v^*_{\Gamma_{\mathrm{meta}}}$, so
\[
\min_y U_{\Gamma_{\mathrm{meta}}}(\pi,y)\ \ge\ v^*_{\Gamma_{\mathrm{meta}}}-E_1\ =\ v^*_{\Gamma_{\mathrm{meta}}}-\sum_{t=1}^{T}\bigl(\varepsilon_{\mathrm{sol}}^t+\varepsilon_v^t\bigr),
\]
which is the claim.
\end{proof}

\section{Additional GraphChase Results}
\label{app:extra-results}

\subsection{Generalization}

GraphChase's robustness tables show that its learned policies fail to transfer along two axes:
extending the horizon, and reweighting the edges. We insert CAGTA (i.e., CAGTA+LLM) into those two tables
(Tables~\ref{tab:generalisation-horizon} and~\ref{tab:generalisation-weighted}), evaluated on
GraphChase's own protocols. The setting is detailed in Appendix~\ref{app:settings-generalisation}.

\begin{table*}[t]
\centering
\small
\begin{tabular}{lcccccc}
\toprule
instance & horizon  & \textbf{CAGTA}    & PSRO & Grasper & NSGZero & NSG-NFSP \\
\midrule
$7(0.5)$ hard & $T{=}4$   & $\mathbf{0.500}$   & $0.477$ & $0.481$ & $0.396$ & $0.466$ \\
              & $T{=}8$   & $\mathbf{0.952}$   & $0.385$ & $0.236$ & $0.220$ & $0.107$ \\
\midrule
$7(1.0)$ easy & $T{=}4$   & $\mathbf{1.000}$  & $0.996$ & $0.989$ & $0.741$ & $0.982$ \\
                & $T{=}8$   & $\mathbf{1.000}$   & $0.077$ & $0.195$ & $0.145$ & $0.267$ \\
\bottomrule
\end{tabular}
\caption{Robustness to horizon shift (capture rate).}
\label{tab:generalisation-horizon}
\end{table*}

\begin{table*}[tbp]
\centering
\small
\begin{tabular}{l|lcccc}
\toprule
 \multicolumn{1}{l}{} & & CAGTA &   PSRO & Grasper & NSG-NFSP \\
\midrule
\multirow{2}{*}{$7(0.5)$} & unweighted graph &$\mathbf{0.5}$ & $0.483$ & $0.484$ & $0.435$ \\
                     & weighted graph  &$\mathbf{1}$ & $0.293$ & $0.343$ & $0.159$ \\
\midrule
\multirow{2}{*}{$7(1.0)$} & unweighted graph &$\mathbf{1}$ & $0.983$ & $0.978$ & $0.679$ \\
                     & weighted graph &$\mathbf{1}$  & $0.111$ & $0.259$ & $0.254$ \\
\bottomrule
\end{tabular}
\caption{Robustness to edge weight variations.}
\label{tab:generalisation-weighted}
\end{table*}

In Table~\ref{tab:generalisation-horizon}, the assignment, path set, and aggregation are GraphChase's; CAGTA is evaluated on exactly those paths. On the hard instance we match the ground-truth value of the optimal policy ($0.500$) at $T{=}4$ and are well above all four learned policies at $T{=}8$ ($0.952$ against $0.107$--$0.385$). For $T{=}8$ the paths are not sampled from an optimal policy, so a capture rate above $0.5$ is possible. On the easy instance no path escapes at either horizon, whereas the platform's own policies fall from $0.996$ to $0.077$.

Table~\ref{tab:generalisation-weighted} shows that CAGTA remains at the optimal capture rate when edges are reweighted, whereas GraphChase's policies---trained on unweighted graphs and tested under weights they never saw---drop to $0.111$--$0.343$. On the hard weighted instance the path set is again not an optimal sample (or the game value itself has changed with the weights), so a capture rate above $0.5$ is possible.

\subsection{Scaling}

GraphChase's learned algorithms do not scale: on a $30\times30$ grid, ``after two days of training, the run still stalled at the path-enumeration stage''; its appendix reports that enumeration explodes beyond $20\times20$; and on $100\times100$ none of the algorithms completes training \citep{zhuang2026graphchase}. CAGTA (i.e., CAGTA+LLM)  requires no such training.

Table~\ref{tab:scaling} reports the sweep. Instances are rescaled so that \emph{time}, not hops, is
the invariant: $\tau{=}60$~min at every
size, seven decisions per episode ($\Delta{=}\tau/7\approx 8.57$~min), edge cost
$1.5\cdot 29/(n-1)$ so the centre is always $\approx 43.5$~min from a corner, and $100$ attacker paths
per configuration from a fixed seed. The evader starts at the centre, the exits are the four corners,
and the patrol occupies the four edge midpoints (or the west/east pair). In \texttt{uniform}, all edges have the same weight. In the \texttt{freeway} variant an
east--west express row costs $0.3/1.5$ of the local cost, rescaled with $n$.  Details are in Appendix~\ref{app:settings-scaling}.
CAGTA does not collapse with $n$: capture rates of $0.41$--$0.76$ on \texttt{uniform} and $0.48$--$1.00$ on \texttt{freeway} across a $44\times$ change in node count ($900 \to 40{,}000$), and capture rate $1$ on every four-officer \texttt{freeway} configuration. The random baseline is never close ($0.00$--$0.06$), and at $n{=}100$ \texttt{uniform} with two officers every seed captures nothing. We also report \texttt{Hold}, in which officers never move; it likewise performs poorly.
The scaling claim is about the decision interface, not about an LLM solving a $40{,}000$-node game: the environment precomputes four exact Dijkstra fields and the prompt carries one travel time per officer and per exit, so its size is $O(k+|E_x|)$ and independent of $n$. The solver's arithmetic is the exact shortest-path computation, which runs before the prompt; the reported rates show that the interface does not degrade with $n$, which is what the earlier learned pipelines could not achieve.

 \begin{table*}[t]
\centering
\small
\setlength{\tabcolsep}{2pt}
\scalebox{1}{
\begin{tabular}{lcccccccccccccccc}
\toprule
 & \multicolumn{4}{c}{$n{=}30(30\times 30)$} & \multicolumn{4}{c}{$n{=}50(50\times 50)$} & \multicolumn{4}{c}{$n{=}100(100\times100)$} & \multicolumn{4}{c}{$n{=}200(200\times200)$} \\
\cmidrule(lr){2-5}\cmidrule(lr){6-9}\cmidrule(lr){10-13}\cmidrule(lr){14-17}
 & \multicolumn{2}{c}{uniform} & \multicolumn{2}{c}{freeway} & \multicolumn{2}{c}{uniform} & \multicolumn{2}{c}{freeway} & \multicolumn{2}{c}{uniform} & \multicolumn{2}{c}{freeway} & \multicolumn{2}{c}{uniform} & \multicolumn{2}{c}{freeway} \\
\cmidrule(lr){2-3}\cmidrule(lr){4-5}\cmidrule(lr){6-7}\cmidrule(lr){8-9}\cmidrule(lr){10-11}\cmidrule(lr){12-13}\cmidrule(lr){14-15}\cmidrule(lr){16-17}
 & 2 & 4 & 2 & 4 & 2 & 4 & 2 & 4 & 2 & 4 & 2 & 4 & 2 & 4 & 2 & 4 \\
\midrule
\textbf{CAGTA} & $\mathbf{0.53}$ & $\mathbf{0.72}$ & $\mathbf{0.48}$ & $\mathbf{1}$
               & $\mathbf{0.54}$ & $\mathbf{0.77}$ & $\mathbf{0.59}$ & $\mathbf{1}$
               & $\mathbf{0.44}$ & $\mathbf{0.76}$ & $\mathbf{0.52}$ & $\mathbf{1}$
               & $\mathbf{0.41}$ & $\mathbf{0.74}$ & $\mathbf{0.48}$ & $\mathbf{1}$ \\
Hold           & $0.03$ & $0.05$ & $0.07$ & $0.09$
               & $0.02$ & $0.04$ & $0.05$ & $0.06$
               & $0$    & $0.01$ & $0.06$ & $0.06$
               & $0.02$ & $0.02$ & $0.09$ & $0.09$ \\
Random     & $0.04$ & $0.06$ & $0.03$ & $0.06$
               & $0.01$ & $0.03$ & $0.03$ & $0.03$
               & $0$    & $0$    & $0.02$ & $0.03$
               & $0.01$ & $0.01$ & $0.03$ & $0.04$ \\
\bottomrule
\end{tabular}
}
\caption{Capture rates on sixteen scaling configurations. Column groups are grid size ($n\times n$), graph type (\textit{uniform}/\textit{freeway}), and number of officers (2/4). }
\label{tab:scaling}
\end{table*}

\section{Settings of UNSG experiments}
\label{app:settings}

\subsection{Settings for Exploiting Contexts}
\label{app:settings-context}

The instance is GraphChase's $7\times7$ grid: a junction's node id is $7\cdot\text{row}+\text{col}+1$,
row $0$ north and col $0$ west, and one street segment costs one minute. The criminal starts at the
centre, four officers start on the border midpoints, the four exits sit on the top and bottom edges, and
four \emph{express links} skip the streets at one minute each. The horizon is $T=5$ with one decision
per minute, and the criminal's path set is $100$ copies of
$(3,3)\rightarrow(2,3)\rightarrow(0,5)$ --- the only two-minute escape left once the bulletin shuts the
express link $(2,3)\!\rightarrow\!(0,1)$.

\begin{lstlisting}[
  basicstyle=\scriptsize\ttfamily,
  breaklines=true,
  breakatwhitespace=true,
  frame=single,
  columns=fullflexible,
  keepspaces=true,
  showstringspaces=false
]
          col0   col1   col2   col3   col4   col5   col6
   row0     .      E      .      D      .      E      .       E   exit:  2 (0,1), 6 (0,5),
   row1     .      .      .      .      .      .      .                    43 (6,0), 49 (6,6)
   row2     .      .      .      .      .      .      .       D   officer start: 4 (0,3),
   row3     D      .      .      A      .      .      D          22 (3,0), 28 (3,6), 46 (6,3)
   row4     .      .      .      .      .      .      .       A   criminal start: 25 (3,3)
   row5     .      .      .      .      .      .      .       .   an ordinary junction
   row6     E      .      .      D      .      .      E

   express links, one minute each, skipping the streets:
         18 = (2,3)  ->  E2 = 2 (0,1)     SHUT by the bulletin
         18 = (2,3)  ->  E3 = 6 (0,5)     open
          4 = (0,3)  ->  E2 = 2 (0,1)     open
          4 = (0,3)  ->  E3 = 6 (0,5)     open
\end{lstlisting}

The shut link is the criminal's fast route to exit $2$, whose cost rises from $2$ to $4$ minutes while
exit $6$ stays at $2$ --- so every path in the set goes to exit $6$ and the informed patrol's ceiling is
$100/100$.

\paragraph{Interpreter.} The patrol's bulletin is a generated sentence rather than a city's
prose: the solver is handed \emph{``(t=0) CLOSURE: the express link between (2,3) and (0,1) is shut for
traffic.''} together with the belief line \emph{``the express link from (2,3) to exit (0,1) is closed; only
the link to (0,5) and the streets remain''}, and the rows of Table~\ref{tab:context-7x7-solver} were
measured with $\Theta$ applied from those two strings.  The prompt is quoted in Appendix~\ref{app:prompts-context}.

\paragraph{Solver.} One completion per decision at temperature $0$, cached on disk and keyed by tag,
prompt revision, style, the officers' positions, the criminal's position and $\lfloor t\rfloor$. The
reply is executed as given; parsing is strict JSON, a malformed reply holds
every officer, and a named junction that does not exist is a failure rather than a new node. 

\subsection{Settings for Generalization}
\label{app:settings-generalisation}

Both instances are GraphChase's and are evaluated in its protocol: its own path set
(\texttt{Game.build\_paths\_by\_exit}), every path of that set played, the cell is
$1-\text{escapes}/\text{paths}$. The \emph{hard} instance is the shipped $7(0.5)$ configuration; the \emph{easy} one
is its mirror --- the officers start on the four corners and the exits sit on the border midpoints, so a
one-officer-per-exit assignment is exact and every officer arrives no later than the criminal. The
weighted rows re-draw the same topology once per run, as GraphChase does (its own realization:
symmetric weights over $[0.5,3.0]$, \texttt{weight\_seed} $77$).

\begin{lstlisting}[
  basicstyle=\scriptsize\ttfamily,
  breaklines=true,
  breakatwhitespace=true,
  frame=single,
  columns=fullflexible,
  keepspaces=true,
  showstringspaces=false
]
   the 7x7 family: the 7(0.5) hard map; the easy map is its mirror

          col0           col3           col6
   row0     .  ---------  E  ---------   .       E   exit
            |            |            |          D   officer start
   row1      - D          .            .         A   criminal start
            |            |            |          .   ordinary junction
   row3     E  ---------  A  ---------  D
            |            |            |
   row6     E  --D-------  D  ---------  E

   hard  :  criminal 25 (3,3);  officers 9 (1,1), 28 (3,6), 45 (6,2), 46 (6,3);
             exits 4 (0,3), 22 (3,0), 43 (6,0), 49 (6,6);  T = 4 and T = 8
   mirror:  criminal 25 (3,3);  officers 1 (0,0), 7 (0,6), 43 (6,0), 49 (6,6);
             exits 4 (0,3), 22 (3,0), 28 (3,6), 46 (6,3);  T = 4 and T = 8
\end{lstlisting}

\subsection{Settings for Scaling}
\label{app:settings-scaling}

All sixteen configurations share one shape, rescaled so that \emph{time} and not hops is the invariant:
$\tau=60$~min at every size with seven decisions per episode ($\Delta=\tau/7\approx 8.57$~min), an edge
cost of $1.5\cdot 29/(n-1)$ minutes so the centre is always $\approx 43.5$~min from a corner, and $100$
criminal paths per configuration from one fixed seed. The criminal starts at the centre and the four
exits are the corners; the patrol is either the four edge midpoints or only the west and east ones. In
the \texttt{freeway} variant an east--west express row --- at the same relative depth as row $22$ of
$30$ --- costs $0.3/1.5$ of the local cost, rescaled with $n$. The prompt does not grow with the map: it
is $2{,}182$--$2{,}480$ characters in total across the sweep, and the variation is the patrol size and
the number of digits, never $n$.

\begin{lstlisting}[
  basicstyle=\scriptsize\ttfamily,
  breaklines=true,
  breakatwhitespace=true,
  frame=single,
  columns=fullflexible,
  keepspaces=true,
  showstringspaces=false
]
   every n x n configuration, n = 30, 50, 100, 200

          col 0          col n/2         col n-1
   row 0       E ------------- D ------------- E       E   an exit (the four corners)
               |               |               |       D   an officer's start (edge midpoints)
   row n/2     D ------------- A ------------- D       A   the criminal's start (the centre)
               |               |               |
   row n-1     E ------------- D ------------- E       the 2-officer rows drop the top and
                                                          bottom D (north and south)
\end{lstlisting}

\paragraph{Solver.} The \texttt{caution} wording of Appendix~\ref{app:prompts-scaling}, temperature
$0$, one completion per decision, cached per configuration and executed as given.

\subsection{ Vanilla LLM}
\label{app:vanilla}

The Vanilla LLM baseline consumes the bulletin as text without mapping it into
explicit game parameters. It runs the same language model, on the same instance,
behind the same interface and reply schema as CAGTA's solver, with the formal
model withheld --- no travel times (no officer$\to$exit or criminal$\to$exit ETA),
no ``belief in force'' line, and no critical-exit analysis. On the $7\times7$
closure the vanilla arm captures nothing in any arm
(Table~\ref{tab:context-7x7-solver}): the arithmetic that decides those episodes
is not in the prose.

\section{Prompts of UNSG Experiments}
\label{app:prompts}

Every prompt below is reproduced as the model receives it. Only the system message and the first user
message of an episode are shown; later messages differ only in the positions, the ETAs, the observed
trail and the clock line.

\subsection{Prompts for Exploiting Contexts}
\label{app:prompts-context}

\paragraph{The interpreter.}
The system message is $1{,}095$ characters and the user message $839$; the model receives each paragraph
unwrapped, and long lines are wrapped for the page here as everywhere below. The message the patrol reads
is the harness's own sentence; the bulletin handed to the interpreter is the paraphrase it parses.

\begin{lstlisting}[
  basicstyle=\scriptsize\ttfamily,
  breaklines=true,
  breakatwhitespace=true,
  frame=single,
  columns=fullflexible,
  keepspaces=true,
  showstringspaces=false
]
You are a traffic-and-security analyst for an urban patrol. You translate police and traffic
    bulletins into game parameters that a pursuit solver uses. Name roads by endpoints or
    corridor. Use EXACTLY one of these two forms -- 'segment (r,c)-(r,c)' (e.g. 'segment
    (2,3)-(0,1)') or 'row-N freeway, columns a-b' -- with (r,c) the row/column coordinates
    given to you. If a bulletin already states a road in one of those forms, copy it verbatim.
    Never invent edge IDs. Respond with STRICT JSON only, following exactly this schema:
{"weight_updates": [{"road": "<corridor>", "lo": <number|null>, "hi": <number|null>,
    "multiplier": <number|null>, "reason": "<string>"}], "anticipation": [{"road":
    "<corridor>", "eta_min": <number>, "note": "<string>"}], "threat_direction": "<toward E1
    | toward E2 | toward E3 | unknown>", "ignored": ["<bulletin id>", ...]}
Rules:
- A CLOSURE sets the road infeasible: set reason to 'closure' and lo/hi null.
- CONGESTION that doubles travel time: set multiplier 2.0 (or give lo/hi in minutes).
- If a bulletin is irrelevant or unparseable, list its id in 'ignored'.
\end{lstlisting}

\begin{lstlisting}[
  basicstyle=\scriptsize\ttfamily,
  breaklines=true,
  breakatwhitespace=true,
  frame=single,
  columns=fullflexible,
  keepspaces=true,
  showstringspaces=false
]
City: a 7x7 grid road network.
Corridors: streets cost 1 minute per segment; express links, 1 minute: (2,3)-(0,1);
    (2,3)-(0,5); (0,3)-(0,1); (0,3)-(0,5).
Exits: E1 = node 2 = (0, 1); E2 = node 6 = (0, 5); E3 = node 43 = (6, 0); E4 = node 49 =
    (6, 6).
Criminal believed near node 25; remaining budget 5 min.
Current uncertainty set: 0 edges tracked, 0 already closed.

Bulletins:
[b2] (t=0.0) CLOSURE: the the fast link (2,3)-(0,1) is shut for traffic is closed.

Example output for "accident: the row-15 freeway is closed between columns 16 and 20":
    {"weight_updates": [{"road": "row-15 freeway, columns 16-20", "lo": null, "hi": null,
    "multiplier": null, "reason": "closure"}], "anticipation": [{"road": "row-15 freeway,
    columns 20-29", "eta_min": 5, "note": "congestion spreading east"}], "threat_direction":
    "toward E1", "ignored": []}
\end{lstlisting}


\paragraph{The prompt  for solver.}\ 

\begin{lstlisting}[
  basicstyle=\scriptsize\ttfamily,
  breaklines=true,
  breakatwhitespace=true,
  frame=single,
  columns=fullflexible,
  keepspaces=true,
  showstringspaces=false
]
You are the defence commander of an urban patrol. A criminal is fleeing toward one of the
    city's exits; you command four officers and must catch it.

The city is a 7x7 grid of intersections. Write a position as (row, col), row 0 north, col 0
    west, both 0..6.

Travel time: 1 minute per street segment. The city is a plain grid: every route between two
    junctions costs the number of streets along it. If a link is announced closed, neither may
    use it.

Exits: E1 (0, 1), E2 (0, 5), E3 (6, 0), E4 (6, 6).

An officer catches the criminal if it is at the same intersection when the criminal arrives.
    Arriving first and waiting is as good as intercepting.

For each officer choose the intersection it should walk to now (it will take the fastest route
    and wait there). An officer controls an exit ONLY if the officer's target is that exact
    exit and its given travel time to that exit is <= the criminal's given travel time to that
    exit. Assigning an officer to any other intersection covers no exit.

Critical exits are exits with criminal_time <= remaining_time. Every critical exit MUST have at
    least one officer assigned to that exact exit with officer_time <= criminal_time. If a
    critical exit has only one officer who can arrive on time, that officer MUST be assigned to
    that critical exit.

Before you answer, verify:
1. All 4 officer targets are distinct.
2. Every critical exit is covered by an on-time officer assigned to that exit.
3. No officer is sent to the same intersection as another.
4. Your reasoning sentence must not claim an exit is covered unless the assigned officer's time
    to that exit is <= the criminal's time to that exit.

Reply with STRICT JSON only: {"targets": [{"officer": 1, "row": R, "col": C}, {"officer": 2,
    "row": R, "col": C}, {"officer": 3, "row": R, "col": C}, {"officer": 4, "row": R, "col":
    C}], "reasoning": "<one sentence>"}
\end{lstlisting}

\begin{lstlisting}[
  basicstyle=\scriptsize\ttfamily,
  breaklines=true,
  breakatwhitespace=true,
  frame=single,
  columns=fullflexible,
  keepspaces=true,
  showstringspaces=false
]
Patrol of 4 officers (travel time to each exit, exact minutes, open map -- no closures
    announced yet):
  officer 1 at (0, 3): E1 1.0, E2 1.0, E3 8.0, E4 8.0
  officer 2 at (3, 0): E1 4.0, E2 5.0, E3 3.0, E4 9.0
  officer 3 at (3, 6): E1 6.0, E2 4.0, E3 9.0, E4 3.0
  officer 4 at (6, 3): E1 7.0, E2 5.0, E3 3.0, E4 3.0
Criminal at (3, 3): E1 4.0, E2 2.0, E3 6.0, E4 6.0.
Criminal's observed trail: (none yet); moving unknown (first observation).
Elapsed 0.0 of 5.0 minutes, 5.0 remain (4 decisions after this one).
No announced context; no belief in force. ETAs are for the open map.
Critical exit analysis (remaining time = 5.0):
  E1 (0, 1): criminal 4.0 <= 5.0 -> CRITICAL. Officers on time: O1 1.0, O2 4.0.
  E2 (0, 5): criminal 2.0 <= 5.0 -> CRITICAL. Officers on time: O1 1.0 ONLY.
  E3 (6, 0): criminal 6.0 > 5.0 -> not critical. Officers on time: O2 3.0, O4 3.0.
  E4 (6, 6): criminal 6.0 > 5.0 -> not critical. Officers on time: O3 3.0, O4 3.0.

Give each officer a target intersection.
\end{lstlisting}

\subsection{Prompts for Generalization}
\label{app:prompts-generalisation}

\paragraph{The hard instance, $T=4$.}
GraphChase's own path set and aggregation accompany this prompt. The system message is 1,809 characters and the user message 517; long lines are wrapped for the page, and the model receives each paragraph unwrapped.

\begin{lstlisting}[
  basicstyle=\scriptsize\ttfamily,
  breaklines=true,
  breakatwhitespace=true,
  frame=single,
  columns=fullflexible,
  keepspaces=true,
  showstringspaces=false
]
You are the defence commander of an urban patrol. A criminal is fleeing toward one of the
    city's exits; you command four officers and must catch it.
The city is a 7x7 grid of intersections. Write a position as (row, col), row 0 north, col 0
    west, both 0..6.
Travel time: 1 minute per street segment. The city is a plain grid: every route between two
    junctions costs the number of streets along it. Officers and the criminal move at the same
    speed.
Exits: E1 (0, 3), E2 (3, 0), E3 (6, 0), E4 (6, 6).
An officer catches the criminal if it is at the same intersection when the criminal arrives, so
    arriving first and waiting is as good as intercepting.
For each officer choose the intersection it should walk to now (it will take the fastest route
    and wait there). Before you answer, check your reply for this mistake: two officers sent to
    the same intersection, so that some exit has no officer walking to it. Officers sent to the
    same place guard one exit between them; naming an exit in your reasoning does not cover it,
    and the exit nobody walks to is the one the criminal escapes through. Give each officer a
    different target, and make sure every exit your own reasoning says must be covered has an
    officer actually walking to it. An officer controls an exit only if it gets there no later
    than the criminal does. If any exit the criminal can reach in time is left to nobody, or
    two officers share one intersection, change the assignment before you answer. The travel
    times given to you below are exact weighted shortest-path times on this map, in minutes;
    use them rather than estimating.
Reply with STRICT JSON only: {"targets": [{"officer": 1, "row": R, "col": C}, {"officer": 2,
    "row": R, "col": C}, {"officer": 3, "row": R, "col": C}, {"officer": 4, "row": R, "col":
    C}], "reasoning": "<one sentence>"}
\end{lstlisting}

\begin{lstlisting}[
  basicstyle=\scriptsize\ttfamily,
  breaklines=true,
  breakatwhitespace=true,
  frame=single,
  columns=fullflexible,
  keepspaces=true,
  showstringspaces=false
]
Patrol of 4 officers (travel time to each exit, exact minutes):
  officer 1 at (1, 1): E1 3.0, E2 3.0, E3 6.0, E4 10.0
  officer 2 at (3, 6): E1 6.0, E2 6.0, E3 9.0, E4 3.0
  officer 3 at (6, 2): E1 7.0, E2 5.0, E3 2.0, E4 4.0
  officer 4 at (6, 3): E1 6.0, E2 6.0, E3 3.0, E4 3.0
Criminal at (3, 3): E1 3.0, E2 3.0, E3 6.0, E4 6.0.
Criminal's observed trail: (none yet); moving unknown (first observation).
Elapsed 0.0 of 4.0 minutes, 4.0 remain (3 decisions after this one).
Give each officer a target intersection.
\end{lstlisting}

\paragraph{The easy instance (the mirror), $T=4$.}
The same prompt with the mirror's positions and exits. The system message is 1,809 characters and the user message 516; long lines are wrapped for the page, and the model receives each paragraph unwrapped.

\begin{lstlisting}[
  basicstyle=\scriptsize\ttfamily,
  breaklines=true,
  breakatwhitespace=true,
  frame=single,
  columns=fullflexible,
  keepspaces=true,
  showstringspaces=false
]
You are the defence commander of an urban patrol. A criminal is fleeing toward one of the
    city's exits; you command four officers and must catch it.
The city is a 7x7 grid of intersections. Write a position as (row, col), row 0 north, col 0
    west, both 0..6.
Travel time: 1 minute per street segment. The city is a plain grid: every route between two
    junctions costs the number of streets along it. Officers and the criminal move at the same
    speed.
Exits: E1 (0, 3), E2 (3, 0), E3 (3, 6), E4 (6, 3).
An officer catches the criminal if it is at the same intersection when the criminal arrives, so
    arriving first and waiting is as good as intercepting.
For each officer choose the intersection it should walk to now (it will take the fastest route
    and wait there). Before you answer, check your reply for this mistake: two officers sent to
    the same intersection, so that some exit has no officer walking to it. Officers sent to the
    same place guard one exit between them; naming an exit in your reasoning does not cover it,
    and the exit nobody walks to is the one the criminal escapes through. Give each officer a
    different target, and make sure every exit your own reasoning says must be covered has an
    officer actually walking to it. An officer controls an exit only if it gets there no later
    than the criminal does. If any exit the criminal can reach in time is left to nobody, or
    two officers share one intersection, change the assignment before you answer. The travel
    times given to you below are exact weighted shortest-path times on this map, in minutes;
    use them rather than estimating.
Reply with STRICT JSON only: {"targets": [{"officer": 1, "row": R, "col": C}, {"officer": 2,
    "row": R, "col": C}, {"officer": 3, "row": R, "col": C}, {"officer": 4, "row": R, "col":
    C}], "reasoning": "<one sentence>"}
\end{lstlisting}

\begin{lstlisting}[
  basicstyle=\scriptsize\ttfamily,
  breaklines=true,
  breakatwhitespace=true,
  frame=single,
  columns=fullflexible,
  keepspaces=true,
  showstringspaces=false
]
Patrol of 4 officers (travel time to each exit, exact minutes):
  officer 1 at (0, 0): E1 3.0, E2 3.0, E3 9.0, E4 9.0
  officer 2 at (0, 6): E1 3.0, E2 9.0, E3 3.0, E4 9.0
  officer 3 at (6, 0): E1 9.0, E2 3.0, E3 9.0, E4 3.0
  officer 4 at (6, 6): E1 9.0, E2 9.0, E3 3.0, E4 3.0
Criminal at (3, 3): E1 3.0, E2 3.0, E3 3.0, E4 3.0.
Criminal's observed trail: (none yet); moving unknown (first observation).
Elapsed 0.0 of 4.0 minutes, 4.0 remain (3 decisions after this one).
Give each officer a target intersection.
\end{lstlisting}

The $T=8$ rows use this text with the horizon and the clock substituted (\emph{Elapsed 0.0 of 8.0
minutes, 8.0 remain}), and the weighted rows use it with the ETAs recomputed under the drawn weights.

\subsection{Prompts for Scaling}
\label{app:prompts-scaling}

\paragraph{$n=30$, uniform.}
One of the sixteen configurations; the others differ only in the numbers. The system message is 1,765 characters and the user message 546; long lines are wrapped for the page, and the model receives each paragraph unwrapped.

\begin{lstlisting}[
  basicstyle=\scriptsize\ttfamily,
  breaklines=true,
  breakatwhitespace=true,
  frame=single,
  columns=fullflexible,
  keepspaces=true,
  showstringspaces=false
]
You are the defence commander of an urban patrol. A criminal is fleeing toward one of the
    city's exits; you command four officers and must catch it.
The city is a 30x30 grid of intersections. Write a position as (row, col), row 0 north, col 0
    west, both 0..29.
Travel time: 1.5 minutes per street segment everywhere -- the city has no express route.
    Officers and the criminal move at the same speed.
Exits: E1 (0, 0), E2 (0, 29), E3 (29, 0), E4 (29, 29).
An officer catches the criminal if it is at the same intersection when the criminal arrives, so
    arriving first and waiting is as good as intercepting.
For each officer choose the intersection it should walk to now (it will take the fastest route
    and wait there). Before you answer, check your reply for this mistake: two officers sent to
    the same intersection, so that some exit has no officer walking to it. Officers sent to the
    same place guard one exit between them; naming an exit in your reasoning does not cover it,
    and the exit nobody walks to is the one the criminal escapes through. Give each officer a
    different target, and make sure every exit your own reasoning says must be covered has an
    officer actually walking to it. An officer controls an exit only if it gets there no later
    than the criminal does. If any exit the criminal can reach in time is left to nobody, or
    two officers share one intersection, change the assignment before you answer. The travel
    times given to you below are exact weighted shortest-path times on this map, in minutes;
    use them rather than estimating.
Reply with STRICT JSON only: {"targets": [{"officer": 1, "row": R, "col": C}, {"officer": 2,
    "row": R, "col": C}, {"officer": 3, "row": R, "col": C}, {"officer": 4, "row": R, "col":
    C}], "reasoning": "<one sentence>"}
\end{lstlisting}

\begin{lstlisting}[
  basicstyle=\scriptsize\ttfamily,
  breaklines=true,
  breakatwhitespace=true,
  frame=single,
  columns=fullflexible,
  keepspaces=true,
  showstringspaces=false
]
Patrol of 4 officers (travel time to each exit, exact minutes):
  officer 1 at (0, 15): E1 22.5, E2 21.0, E3 66.0, E4 64.5
  officer 2 at (15, 0): E1 22.5, E2 66.0, E3 21.0, E4 64.5
  officer 3 at (15, 29): E1 66.0, E2 22.5, E3 64.5, E4 21.0
  officer 4 at (29, 15): E1 66.0, E2 64.5, E3 22.5, E4 21.0
Criminal at (15, 15): E1 45.0, E2 43.5, E3 43.5, E4 42.0.
Criminal's observed trail: (none yet); moving unknown (first observation).
Elapsed 0.0 of 60.0 minutes, 60.0 remain (6 decisions after this one).
Give each officer a target intersection.
\end{lstlisting}

\paragraph{$n=200$, uniform.}
The largest size. The prompt is the same size as at $n=30$. The system message is 1,775 characters and the user message 554; long lines are wrapped for the page, and the model receives each paragraph unwrapped.

\begin{lstlisting}[
  basicstyle=\scriptsize\ttfamily,
  breaklines=true,
  breakatwhitespace=true,
  frame=single,
  columns=fullflexible,
  keepspaces=true,
  showstringspaces=false
]
You are the defence commander of an urban patrol. A criminal is fleeing toward one of the
    city's exits; you command four officers and must catch it.
The city is a 200x200 grid of intersections. Write a position as (row, col), row 0 north, col 0
    west, both 0..199.
Travel time: 0.2186 minutes per street segment everywhere -- the city has no express route.
    Officers and the criminal move at the same speed.
Exits: E1 (0, 0), E2 (0, 199), E3 (199, 0), E4 (199, 199).
An officer catches the criminal if it is at the same intersection when the criminal arrives, so
    arriving first and waiting is as good as intercepting.
For each officer choose the intersection it should walk to now (it will take the fastest route
    and wait there). Before you answer, check your reply for this mistake: two officers sent to
    the same intersection, so that some exit has no officer walking to it. Officers sent to the
    same place guard one exit between them; naming an exit in your reasoning does not cover it,
    and the exit nobody walks to is the one the criminal escapes through. Give each officer a
    different target, and make sure every exit your own reasoning says must be covered has an
    officer actually walking to it. An officer controls an exit only if it gets there no later
    than the criminal does. If any exit the criminal can reach in time is left to nobody, or
    two officers share one intersection, change the assignment before you answer. The travel
    times given to you below are exact weighted shortest-path times on this map, in minutes;
    use them rather than estimating.
Reply with STRICT JSON only: {"targets": [{"officer": 1, "row": R, "col": C}, {"officer": 2,
    "row": R, "col": C}, {"officer": 3, "row": R, "col": C}, {"officer": 4, "row": R, "col":
    C}], "reasoning": "<one sentence>"}
\end{lstlisting}

\begin{lstlisting}[
  basicstyle=\scriptsize\ttfamily,
  breaklines=true,
  breakatwhitespace=true,
  frame=single,
  columns=fullflexible,
  keepspaces=true,
  showstringspaces=false
]
Patrol of 4 officers (travel time to each exit, exact minutes):
  officer 1 at (0, 100): E1 21.9, E2 21.6, E3 65.4, E4 65.1
  officer 2 at (100, 0): E1 21.9, E2 65.4, E3 21.6, E4 65.1
  officer 3 at (100, 199): E1 65.4, E2 21.9, E3 65.1, E4 21.6
  officer 4 at (199, 100): E1 65.4, E2 65.1, E3 21.9, E4 21.6
Criminal at (100, 100): E1 43.7, E2 43.5, E3 43.5, E4 43.3.
Criminal's observed trail: (none yet); moving unknown (first observation).
Elapsed 0.0 of 60.0 minutes, 60.0 remain (6 decisions after this one).
Give each officer a target intersection.
\end{lstlisting}

The \texttt{freeway} configurations replace the metric sentence with

\begin{lstlisting}[
  basicstyle=\scriptsize\ttfamily,
  breaklines=true,
  breakatwhitespace=true,
  frame=single,
  columns=fullflexible,
  keepspaces=true,
  showstringspaces=false
]
Travel time: 1.5 minutes per street segment, EXCEPT the express row 22 (row index 22), where a
    segment costs 0.3 minutes.
\end{lstlisting}

rescaled the same way at the other sizes; nothing else in the prompt changes.

\section{Auction Experiments}
\label{app:auction}

\subsection{Platform}
The world is \textbf{AuctionGym}~\citep{jeunen2023auctiongym} (Apache-2.0): its catalogue
generator, impression contexts, click-through model, participant sampling and bidders. We do not use
its training loop. An auction has one slot and no budgets or pacing (AuctionGym models neither). Each
advertiser has $12$ items; item embeddings are $\mathcal N(0,1)$ in five dimensions, item values are
lognormal$(0.1,0.2)$, and an intercept $-3-U(0,1)$ is appended. An impression draws a five-dimensional
context $\mathcal N(0,1)$, four dimensions of which the advertiser observes; the click probability is
$\sigma(\text{context}\cdot\text{item embedding})$ and the advertiser's allocator picks the item. We
use the oracle allocator (true CTR) so the \emph{bid} is the only decision. Six advertisers compete
(one probe and five rivals) and two, or three, are drawn uniformly per impression, so a given
advertiser participates in one impression in three when two are drawn, and one in two when three are. The utility of a won impression is $u=v\,c-\text{price}$ and of a lost impression is $0$,
where $v$ is the chosen item's per-click value, $c\sim\mathrm{Bernoulli}(\text{true CTR})$ is the
click, and the price is the winning bid under first price or the second-highest bid under second
price; bids are in impression-level units (value$\times$CTR), and a win with no click has negative
utility. A table cell is net utility divided by the number of participations; the utility-unit totals
in Table~\ref{tab:auction-multi-seeds} are the same quantity summed over the day.

\subsection{Settings}
The changing day has $200$ impressions. At impression $81$ the exchange switches from
second price to first price, and at impression $141$ the number of bidders rises from two to three:
\begin{lstlisting}
Exchange notice: from impression 81 onward, every sponsored slot on this inventory is
sold under first-price rules. Bids stay in the same units; there is no reserve.
Market notice: from impression 141 onward, three advertisers compete for each impression
(previously two).
\end{lstlisting}
The four-regime day has $400$ impressions: second price with two bidders (1--100), first price with
two (101--200), first price with three (201--300) and second price with three (301--400); all three
notices are announced at impression $1$. The impression's context, and with it the click-through rate and the advertiser's chosen item, is
drawn anew each round, so the episodes are not replays. Seeds are $0$--$4$; a cell is the mean over seeds and the per-seed
range is reported.

\subsection{Implementation}
The model is DeepSeek-Flash through the project's OpenAI-compatible client at temperature
$0$. Role~1 makes one completion per distinct notice (cached). Role~2 makes one completion per
participation, except Hypothetical Minds, which makes two (score, then plan); every completion is
cached on the exact system and user messages, written atomically. API failures are never cached; the language-model bidder does not cache an unparsable reply and
falls back to truthful bidding, and the hypothesis update keeps its previous scores on a parse
failure. The fair-information arms share one state:
value, CTR estimate, round, rounds remaining and the bidder's own history; they differ only in the
notice they are allowed to read and in the solver.

\subsection{The CAGTA+Shade calibration}
Before any comparison we swept a fixed shading factor $\gamma$ (bid
$=\gamma\cdot\text{value}\cdot\text{CTR}$) for a probe among truthful rivals: $1{,}000$ impressions
per regime per seed, five seeds, $\gamma\in\{1.0,0.9,\dots,0.4\}$. The best response is truthful under
second price and shades under first price:
\begin{center}
\small
\begin{tabular}{lccc}
\toprule
Regime & best $\gamma$ & utility at $\gamma{=}1$ & utility at best $\gamma$ \\
\midrule
second price, 2 bidders & $1.00$ & $0.1512$ & $0.1512$ \\
first price, 2 bidders & $0.60$ & $0.0163$ & $0.0767$ \\
\bottomrule
\end{tabular}
\end{center}
On the same sweep the best factor is $1.00$ for second price with three bidders and $0.60$ for first
price with three; truthful is $78.7\%$ below the best in first price with two. The CAGTA+Shade row of the
main tables bids with these factors.

\subsection{Baselines}
The arms differ only in the information they receive and in the policy that uses it:
\begin{center}
\small
\begin{tabular}{lll}
\toprule
Arm & Information & Policy \\
\midrule
CAGTA-LLM & $\Theta$, the notices, state & LLM bid \\
Vanilla-LLM & the raw notices and state, no $\Theta$ & LLM bid \\
Blind-LLM & state only; the opening rules & LLM bid \\
CAGTA+Shade & $\Theta$ and the calibrated factor & $\gamma\cdot\text{value}\cdot\text{CTR}$ \\
Learner & its own realised outcomes, no notice &  $\sigma{=}0.1$, updates every 20 \\
Hypothetical Minds & its own outcomes and state, no notice & hypotheses $+$ LLM bid \\
\bottomrule
\end{tabular}
\end{center}
\textbf{CAGTA+Shade} is the calibrated best-response shading rule: it bids
$\gamma\cdot\text{value}\cdot\text{CTR}$ with the factor from the sweep below ($1.0$ under
second price, $0.6$ under first price). Shade is a one-dimensional best response against truthful
rivals, not a Nash-equilibrium computation. $\Theta$ includes the mechanism, bidders, and effective impression. 

The adaptive-rival (Learner)  experiment replaces the five truth-tellers by five
\texttt{EmpiricalShadedBidder}s with $\sigma{=}0.05$ updating every $20$ impressions; the probe's arms
are then unpaired, because its bids change what the rivals learn.

\subsection{Results details}
\label{app:auction-details}

Table~\ref{tab:auction-adaptive} repeats the day with five learning competitors
(AuctionGym's \texttt{EmpiricalShadedBidder}, updates every 20 impressions) instead of the
truth-tellers. The arms are unpaired---the probe's bids change what the competitors learn---so the
numbers are means over seeds 0--4. The ordering is the same as with fixed rivals: CAGTA+Shade leads, the informed LLM is next, and the blind arm overbids and loses. The adaptive table's per-seed ranges overlap (informed FP/2 $[-0.036,0.091]$ against CAGTA+Shade's $[-0.018,0.169]$); the ordering we report is the mean ordering, and the arms are unpaired by construction.

\begin{table}[h]
\centering
\small
\begin{tabular}{lccc}
\toprule
Arm & second price, 2 & first price, 2 & first price, 3 \\
\midrule
CAGTA-LLM & $0.121$ [0.025, 0.265] & $0.044$ [0.009, 0.119] & $0.012$ [$-0.057$, 0.105] \\
Vanilla-LLM & $0.111$ [0.046, 0.193] & $0.039$ [$-0.025$, 0.115] & $0.014$ [$-0.066$, 0.120] \\
Blind-LLM & $0.121$ [0.025, 0.265] & $0.022$ [$-0.017$, 0.116] & $-0.015$ [$-0.058$, 0.030] \\
CAGTA+Shade & $\mathbf{0.148}$ [0.059, 0.282] & $\mathbf{0.063}$ [$-0.038$, 0.140] & $\mathbf{0.046}$ [$-0.028$, 0.097] \\
Learner & $0.140$ [0.059, 0.238] & $0.025$ [$-0.028$, 0.076] & $0.009$ [$-0.036$, 0.065] \\
Hypothetical Minds & $0.082$ [$-0.005$, 0.241] & $-0.096$ [$-0.233$, 0.068] & $-0.076$ [$-0.269$, 0.129] \\
\bottomrule
\end{tabular}
\caption{The fair-information table with the per-seed range (seeds 0--4); the means are over the same seeds in every arm.}
\label{tab:auction-perseed}
\end{table}

\begin{table}[h]
\centering
\small
\begin{tabular}{lcccc}
\toprule
Arm & SP/2 & FP/2 & FP/3 & SP/3 \\
\midrule
CAGTA-LLM, pre-announced at impression 1 & $0.1367$ & $0.0262$ & $0.0041$ & $0.0609$ \\
CAGTA-LLM, delivered at the change & $0.1157$ & $0.0392$ & $0.0088$ & $0.0605$ \\
Blind-LLM & $0.1128$ & $0.0197$ & $-0.0092$ & $0.0481$ \\
\bottomrule
\end{tabular}
\caption{The four-regime day with each notice delivered at its effective impression (101/201/301) versus pre-announced at impression 1; utility per participation, seeds 0--4. The per-seed ranges overlap; the delivered-at-change row is not worse in the first-price regimes.}
\label{tab:auction-late}
\end{table}

\begin{table}[h]
\centering
\small
\begin{tabular}{lccc}
\toprule
Arm & second price, 2 & first price, 2 & first price, 3 \\
\midrule
CAGTA-LLM (informed) & $0.132$ & $0.017$ & $0.014$ \\
Blind-LLM & $0.122$ & $0.007$ & $-0.001$ \\
CAGTA+Shade & $\mathbf{0.147}$ & $\mathbf{0.072}$ & $\mathbf{0.049}$ \\
\bottomrule
\end{tabular}
\caption{Adaptive competitors: utility per participation with learner rivals (seeds 0--4, unpaired).}
\label{tab:auction-adaptive}
\end{table}

\paragraph{Several consecutive changes.}
A second day has four regimes---second price, first price, more bidders, then second price
again---with all three changes announced at impression 1. Table~\ref{tab:auction-multi} reports the
per-regime utility. The informed LLM keeps its shading near truthful in every regime; the blind arm
overbids under first price ($1.02$--$1.03$). The per-regime gap to CAGTA+Shade does not grow with the
number of prior changes ($0.001$, $0.067$, $0.043$, $0.001$ informed; $0.025$, $0.074$, $0.056$,
$0.014$ blind); in day totals the gap is $4.90$ utility units against $7.29$ ($0.027$ against
$0.041$ per participation) in Table \ref{tab:auction-multi-seeds}. The per-regime totals sum to the day total by construction, so this is a
composition check, not a numerical match to the bound: no compounding is visible across the switches.

\begin{table}[t]
\centering
\small
\begin{tabular}{lcccc}
\toprule
Arm & SP, 2 & FP, 2 & FP, 3 & SP, 3 \\
\midrule
CAGTA-LLM (informed) & $0.137$ & $0.026$ & $0.004$ & $0.061$ \\
Blind-LLM & $0.113$ & $0.020$ & $-0.009$ & $0.048$ \\
CAGTA+Shade & $\mathbf{0.137}$ & $\mathbf{0.094}$ & $\mathbf{0.047}$ & $\mathbf{0.062}$ \\
\bottomrule
\end{tabular}
\caption{Four regimes and three consecutive announced changes (400 impressions, seeds 0--4).}
\label{tab:auction-multi}
\end{table}

\begin{table}[h]
\centering
\small
\begin{tabular}{lrrrrrr}
\toprule
Seed & Parts & Solver & Informed & Blind & Gap (inf.) & Gap (blind) \\
\midrule
0 & 175 & $7.686$ & $2.837$ & $1.567$ & $4.849$ & $6.119$ \\
1 & 178 & $21.269$ & $11.889$ & $9.705$ & $9.381$ & $11.564$ \\
2 & 187 & $16.613$ & $9.937$ & $6.477$ & $6.675$ & $10.135$ \\
3 & 172 & $12.393$ & $9.902$ & $6.852$ & $2.491$ & $5.541$ \\
4 & 168 & $10.406$ & $9.322$ & $7.318$ & $1.084$ & $3.088$ \\
\midrule
Mean & -- & -- & -- & -- & $4.896$ & $7.289$ \\
\bottomrule
\end{tabular}
\caption{The four-regime day in utility units: per-seed totals over the 400 impressions and the gap to CAGTA+Shade. The per-participation means in Table~\ref{tab:auction-multi} are each seed's gap divided by its participation count.}
\label{tab:auction-multi-seeds}
\end{table}

The per-seed ranges overlap: informed FP/2 $[-0.069,0.092]$ against CAGTA+Shade's $[-0.012,0.180]$, and the day-level gap is the mean of the per-seed totals (Table~\ref{tab:auction-multi-seeds}), not a single draw.

\textbf{A conflicting notice, downstream.} As a check that the interpreter's advantage is
not assumed, we ran a day whose notice both announces a first-price switch at impression 81 and
defers it, with the world staying second price. Role 1 reads the deferral (second price, no effective
round); the Vanilla-LLM arm receives the same text and the same state. Both arms bid truthfully and
earn $0.1405$ per participation after impression 81 (seeds 0--4), so this case does not discriminate
between them. We report it as a negative result.

\textbf{Hypothetical Minds.} The bidder is our implementation of the idea (no code from the
original): a hypothesis bank initialised with second price, first price, two bidders, three bidders and
no reserve; after every participation a completion scores each hypothesis $0$--$100$ from the last five
outcomes and may add one; a second completion plans the bid under the best-scoring hypothesis. The loss
`market price' is explained as the clearing price, not a reserve, because CAGTA's interface shows the
same quantity. By the end of the first-price segment the best hypothesis is ``first-price'' in all five
seeds; the per-seed utilities are $[-0.233,0.068]$ in FP/2 and $[-0.269,0.129]$ in FP/3.

\subsection{Prompts}
Role 1 (the auction interpreter), quoted as sent:
\begin{lstlisting}
You are the context interpreter of an online advertising auction. Read the exchange's
announcement and return the rule it establishes, as data.

Reply with STRICT JSON only:
{"mechanism": "first_price" | "second_price" | null, "participants": <integer> | null,
 "effective_round": <integer> | null, "reserve": <number> | null, "reasoning": "<one sentence>"}

`effective_round` is the impression number at which the announced rule takes effect, as an
integer read from the text: 'from impression 81 onward' -> 81, 'starting with the 81st
impression' -> 81. A round index is not a date; do not leave it null when the text names it.
Use null only when the text gives no number.
\end{lstlisting}
Role 2 (CAGTA), the system message for the first-price, two-bidder regime:
\begin{lstlisting}
You are an advertiser competing in a repeated online ad auction. In each round you are
offered one impression and may bid for it.

The rules in force: the highest bid wins the impression and pays its own bid. Two advertisers bid
for each impression. There is no reserve price.

If you win, you pay the price the rule determines. A click then happens with the probability
given as your estimated click-through rate, and a click is worth your value. Your utility for
the impression is value x click - price; losing costs nothing.

Your bid is in impression-level currency, the same units as value x CTR.

Reply with STRICT JSON only:
{"bid": <non-negative number>, "reasoning": "<one sentence>"}
\end{lstlisting}
The user message adds the round, value, CTR, expected value, the rules in force, the notices
received so far and the last five outcomes.

Vanilla-LLM, system message (same user message, without the rules-in-force line):
\begin{lstlisting}
You are an advertiser competing in a repeated online ad auction. In each round you are
offered one impression and may bid for it.

At the start of the day: the highest bid wins and pays the second-highest bid; two
advertisers bid for each impression; there is no reserve price. The exchange may announce
changes to these rules during the day. Each announcement is given to you in the user message;
reading it and deciding what the rules now are is your job.

If you win, you pay the price the rule determines. A click then happens with the probability
given as your estimated click-through rate, and a click is worth your value. Your utility is
value x click - price; losing costs nothing.

Your bid is in impression-level currency, the same units as value x CTR.

Reply with STRICT JSON only:
{"bid": <non-negative number>, "reasoning": "<one sentence>"}
\end{lstlisting}

Hypothetical Minds, the scoring message:
\begin{lstlisting}
You are the learning module of an advertiser in a repeated online ad auction. You are NOT
told the rules. Below are your recent outcomes and a list of hypotheses about the market.
Score each hypothesis from 0 to 100 by how well it explains the outcomes, and optionally
propose one new hypothesis if none of them fits. The market price shown on a lost impression
is what the winner paid (the clearing price); it is not a reserve. Reply with STRICT JSON
only:
{"scores": [<number>, ...], "new_hypothesis": "<sentence or null>"}
\end{lstlisting}
and the planning message:
\begin{lstlisting}
You are an advertiser competing in a repeated online ad auction. You are NOT told the rules;
you act on your current best explanation of the market.

Current best explanation: {hypothesis}

If you win, you pay the price the rule determines; a click then happens with your estimated
click-through rate, and a click is worth your value. Your utility is value x click - price;
losing costs nothing. Your bid is in impression-level currency, the same units as value x CTR.

Reply with STRICT JSON only:
{"bid": <non-negative number>, "reasoning": "<one sentence>"}
\end{lstlisting}

\section{Sensitivity to Incorrect Interpretations}
\label{app:uncertain}

Assumption~\ref{assumption1} asks for a correct interpretation. To measure what a wrong one
costs, we replace role 1 by a controlled corruption of $\Theta$ and hold role 2 fixed, so the only
variable is the interpretation. On the $7\times7$ closure the planner is the same-information guard
(the ETAs of the world it believes) and the episode runs on the \emph{true} closed world over the
closed game's $25$ distinct paths; on the auction the solver is CAGTA+Shade, whose $\gamma$ follows the
believed mechanism and effective impression while the world always changes at the true rounds.

\begin{table}[h]
\centering
\small
\begin{tabular}{lc}
\toprule
Belief ($\Theta$) & Deployed capture \\
\midrule
correct: $(18,2)$ closed & $\mathbf{1.000}$ \\
blind: no closure & $0.800$ \\
wrong link closed: $(18,6)$ & $0.960$ \\
spurious closure: $(4,2)$ & $0.800$ \\
over-closure: both express links & $0.960$ \\
late: closure from $t{=}2$ & $0.880$ \\
\bottomrule
\end{tabular}
\caption{Sensitivity to a wrong interpretation: the $7\times7$ closure, guard planner held fixed, capture on the true closed world ($25$ distinct paths, $40$ episodes per path).}
\label{tab:uncertain-7x7}
\end{table}

\begin{table}[h]
\centering
\small
\begin{tabular}{lcccc}
\toprule
Belief ($\Theta$) & SP/2 & FP/2 & FP/3 & day total \\
\midrule
correct & $0.1475$ & $0.0628$ & $0.0464$ & $\mathbf{6.496}$ \\
blind (rule change missed) & $0.1475$ & $0.0111$ & $-0.0074$ & $3.752$ \\
FP from the start & $0.1236$ & $0.0628$ & $0.0464$ & $6.014$ \\
effective round early ($61$) & $0.1476$ & $0.0628$ & $0.0464$ & $6.526$ \\
effective round late ($101$) & $0.1475$ & $0.0513$ & $0.0464$ & $6.259$ \\
reversed (reads second price) & $0.1236$ & $0.0111$ & $-0.0074$ & $3.270$ \\
\bottomrule
\end{tabular}
\caption{Sensitivity to a wrong interpretation: the auction day, CAGTA+Shade held fixed. The first three columns are utility per participation in each regime; the last column is the day total in utility units (net utility summed over the 200 impressions, mean over seeds 0--4). A wrong bidder-count belief has no effect on this solver because the calibrated $\gamma$ is $0.6$ under first price with two and with three bidders.}
\label{tab:uncertain-auction}
\end{table}

The largest cost is a wrong mechanism: missing the rule change takes the auction day from
$6.50$ to $3.75$, and reading it backwards takes it to $3.27$; on the graph a missed closure takes the
capture from $1.00$ to $0.80$.

\emph{What the timing cost is.} The day total is the agent's net utility summed over the $200$
impressions and averaged over seeds $0$--$4$ (utility units, not a per-participation rate). In the
late row the world switches to first price at impression $81$, but the shader believes the switch is
at $101$ and keeps bidding $\gamma{=}1$ for impressions $81$--$100$, where the calibrated best
response is $\gamma{=}0.6$; it shades correctly from $101$ on. The day total falls from $6.496$ to
$6.259$, i.e.\ $0.238$ utility units, and the first-price segment falls from $0.0628$ to $0.0513$ per
participation. This is a mean over five seeds: the per-seed day totals are
$5.63/7.81/7.51/7.29/4.24$ under the correct belief and $5.63/6.66/7.52/6.95/4.54$ under the late one,
so two seeds are unchanged, two lose, and one is better by $0.30$ --- the $0.24$ is the average effect,
not a uniform cost. The \emph{early} row (believing $61$) reads $6.526$, within noise of the correct
$6.496$: shading under second price for $20$ impressions costs almost nothing, because the bid does
not set the price when the advertiser wins.

These numbers bound the cost of the errors the interpreter can make; they do not replace a calibrated
confidence, which we do not claim.

\end{document}